\documentclass[11pt]{article}

\usepackage[preprint]{acl}

\usepackage{times}
\usepackage{latexsym}
\usepackage[T1]{fontenc}
\usepackage[utf8]{inputenc}
\usepackage{microtype}
\usepackage{inconsolata}
\usepackage{graphicx}
\usepackage{booktabs}
\usepackage{amsmath,amssymb}
\usepackage{xcolor}

\newcommand{\method}{LiTe}

\newcommand{\pub}{\textsuperscript{$\dagger$}} %

\title{LiTe: A Linear Probe Is Enough to Stop Latent Reasoning}

\author{Jinho Ju \quad Minhyeok Lee\thanks{Corresponding author.}}

\begin{document}
\maketitle

\begin{abstract}
Latent chain-of-thought (CoT) models reason through a fixed number $K$ of continuous latent steps and spend the same computation on easy and hard questions.
Their answers usually settle before step $K$, at a step that varies across questions.
We show that a linear probe on the latent thoughts of a frozen model is enough to decide when to stop.
\method{} (Linear Thought Exit) uses such a probe, a logistic regression with $d{+}1$ parameters, as a plug-and-play stopping gate.
Its training labels are derived from the number of steps in the reference solution and require no additional annotation.
At inference, reasoning ends at the first step whose stop probability exceeds a threshold chosen on validation data.
Across 20 frozen models (five backbones, four methods), \method{} reduces latent steps by 30\% on average and by up to 73\% while keeping average accuracy within 0.31 points of the original models.
This also lowers end-to-end latency.
The number of steps adapts to difficulty, growing with the length of the reference solution and shrinking on easier test sets.
Compared with two stopping methods that retrain the backbone (a reinforcement-learning policy and a jointly trained exit head), \method{} loses less accuracy and trains in minutes rather than tens of GPU-hours.
\end{abstract}

\section{Introduction}
\label{sec:intro}

\begin{figure*}[t]
  \centering
  \includegraphics[width=\textwidth]{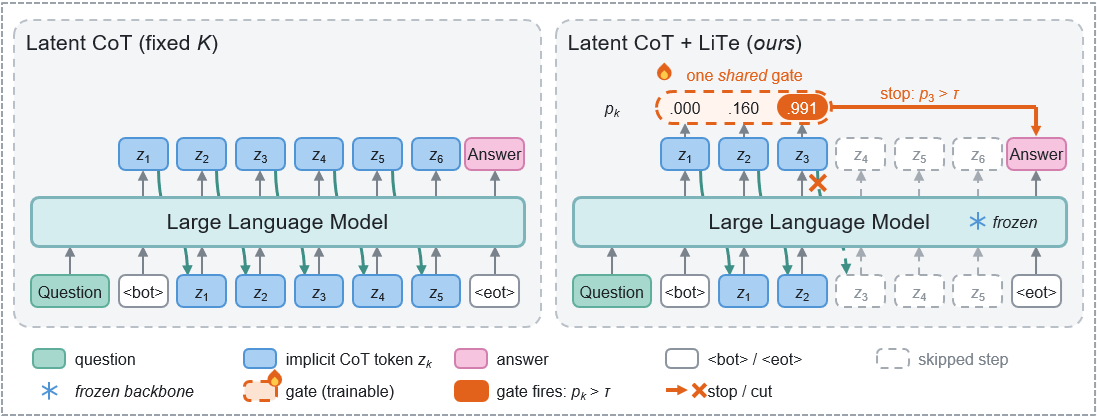}
  \caption{Left: a latent-CoT model runs the same $K$ latent steps on every question. Right: \method{} keeps the model frozen and adds one shared linear gate that reads each latent thought $z_k$ and outputs a stop probability $p_k$. At the first step with $p_k > \tau$, latent reasoning ends and the answer is decoded without computing the remaining steps. The $p_k$ values are from Gemma-4-E2B SIM-CoT (Coconut) on a GSM8K test question; $K$ is drawn as 6 for readability.}
  \label{fig:overview}
\end{figure*}

Large language models (LLMs) solve multi-step problems more reliably when they write intermediate steps before the answer, known as chain-of-thought (CoT) reasoning \citep{wei2023chainofthoughtpromptingelicitsreasoning,kojima2023largelanguagemodelszeroshot}.
Each written step is decoded token by token, so long reasoning chains raise inference cost.
Latent CoT models such as Coconut \citep{hao2026traininglargelanguagemodels}, CODI \citep{shen2025codicompressingchainofthoughtcontinuous} and SIM-CoT \citep{wei2025simcotsupervisedimplicitchainofthought} reduce this cost by replacing the written steps of explicit CoT with a few continuous latent thoughts.
Each latent step feeds the last hidden state back into the model as the next input.
Explicit CoT ends when the model writes its answer, but a latent thought is a hidden state rather than a token and carries no such end signal.
The number of latent steps $K$ is therefore fixed when the model is trained, so an easy question receives as many latent steps as a hard one.

Many of these steps are unnecessary, and which ones are unnecessary depends on the question.
Across the 20 latent-CoT models in our study, accuracy is already within 0.5 points of its full-$K$ value after about two thirds of the $K$ steps (Section~\ref{sec:background}).
If each question instead stopped as soon as its answer no longer changed, latent steps would fall by 58\% with exactly the same answers.

Two recent methods decide for each question when to stop latent reasoning.
LWTS fine-tunes the model with reinforcement learning to emit a stop signal \citep{ning2025learningstopadaptivelatent}, and ReMi trains an exit head together with the backbone.\footnote{ReMi: Efficient Latent Reasoning with Content-Aware Stopping, an anonymous ACL Rolling Review submission available at \url{https://openreview.net/forum?id=3isPRVBh1c}.}
Because both methods update the backbone, each model needs a new training run of tens of GPU-hours, and the retrained model can lose accuracy.

We instead ask whether the latent thoughts of a frozen latent-CoT model already encode that its answer is ready.
We propose \method{} (Linear Thought Exit), a linear probe \citep{alain2018understandingintermediatelayersusing} that serves as a stopping gate (Figure~\ref{fig:overview}).
The gate is a logistic regression with $d{+}1$ parameters and is shared by all steps.
Its training labels mark a step as ready to stop once the step index exceeds the number of steps in the reference solution.
These labels need no annotation beyond the reference solutions that latent-CoT training already uses.
At inference, the model stops at the first step whose stop probability exceeds a threshold chosen on validation data.

Our contributions are:
\begin{itemize}
  \item An analysis of 20 latent-CoT models, showing that accuracy saturates well before step $K$ and that each question's answer settles at a different step, so stopping each question separately can save far more steps than stopping all questions at the same step (Section~\ref{sec:background}).
  \item \method{}, a plug-and-play stopping gate that is attached to a frozen latent-CoT model without changing the backbone and stops early on questions that do not need all $K$ steps. It is trained in minutes on one GPU from labels derived from reference solutions (Section~\ref{sec:method}).
  \item Experiments on 20 models: \method{} reduces latent steps by 30\% on average (up to 73\% for a single model) on the four main test sets, with an accuracy drop of 0.31 points, and loses less accuracy than LWTS and ReMi, which retrain the backbone (Section~\ref{sec:results}). Our analysis shows that the gate's output tracks the end of the reference solution, and that when stopping early changes an answer, the full-$K$ answer was usually already wrong (Section~\ref{sec:analysis}).
\end{itemize}

\section{Related Work}
\label{sec:related}

\paragraph{Latent reasoning with a fixed number of steps.}
Explicit CoT writes out the reasoning steps as text before the answer \citep{wei2023chainofthoughtpromptingelicitsreasoning}.
Implicit CoT first distilled this written reasoning into hidden states \citep{deng2023implicitchainthoughtreasoning} and later internalized CoT tokens step by step \citep{deng2024explicitcotimplicitcot}.
Coconut \citep{hao2026traininglargelanguagemodels}, CODI \citep{shen2025codicompressingchainofthoughtcontinuous} and SIM-CoT \citep{wei2025simcotsupervisedimplicitchainofthought} replace the written steps with continuous latent thoughts (Section~\ref{sec:background}).
These methods fix the number of latent steps at training time and use it for every question.

\paragraph{Stop heads for latent reasoning.}
Two methods add a stop head to a latent-CoT model, as \method{} does.
LWTS adds a linear binary head and trains it together with the backbone, first with supervised fine-tuning and then with reinforcement learning \citep{ning2025learningstopadaptivelatent}.
ReMi trains an exit head jointly with the backbone.
Both retrain the backbone, whereas \method{} trains only its gate on a frozen checkpoint.
AdaAnchor takes a different route and halts when its latent anchors stop changing \citep{sheshanarayana2026thinkinglatentsadaptiveanchor}.
It needs no stop head, but the anchors and LoRA adapters it relies on must be trained, so it cannot be added to an already trained Coconut or CODI model.

\paragraph{Adaptive computation and early exit.}
Adaptive Computation Time and PonderNet learn a halting unit together with the network \citep{graves2017adaptivecomputationtimerecurrent,banino2021pondernetlearningponder}.
Early-exit transformers attach classifiers to intermediate layers and exit at the first layer whose classifier is confident enough, with the threshold chosen on held-out data \citep{elbayad2020depthadaptivetransformer,xin-etal-2020-deebert,liu-etal-2020-fastbert,zhou2020bertlosespatiencefast,elhoushi2024layerskipenablingearlyexit}.
CALM and related methods calibrate such thresholds so that outputs stay close to those of the full model \citep{schuster2022confidentadaptivelanguagemodeling,angelopoulos2022learntestcalibratingpredictive,jazbec2024fastsafeearlyexitingrisk}.
\method{} applies the same idea, a lightweight classifier with a threshold chosen on held-out data, across latent steps rather than layers.

\paragraph{Stopping explicit CoT with hidden-state probes.}
A linear probe is a linear classifier trained on the hidden states of a frozen model \citep{alain2018understandingintermediatelayersusing}.
For explicit CoT, which writes its reasoning as text, DEER stops generation when the model is confident in a trial answer \citep{yang2025dynamicearlyexitreasoning}.
Other methods train probes on the hidden states of the reasoning model.
Thought calibration trains linear probes with labels produced by another language model and chooses the stopping threshold on held-out data \citep{wu2025thoughtcalibrationefficientconfident}.
\citet{zhang2025reasoningmodelsknowtheyre} and LYNX \citep{akgul2025lynxlearningdynamicexits} train probes that predict whether stopping at the current point would give a correct answer.
In method, \method{} is closest to thought calibration, but it stops latent steps rather than text generation, and its labels come from the length of the reference solution, without another model or checking the model's answers.

\section{Background and Motivation}
\label{sec:background}

\paragraph{Latent-CoT models.}
A latent-CoT model reads a question $x$ and then runs $K$ latent steps.
At step $k$, it produces a latent thought $z_k \in \mathbb{R}^d$, the last hidden state, which becomes the input to step $k{+}1$.
After the last step, the model appends an end-of-thought token and decodes the answer.
If this token is instead appended after an earlier step $k < K$, the model answers after $k$ latent steps, and we write $\hat{a}_k(x)$ for this answer.

\paragraph{Latent-CoT methods.}
We apply \method{} to models trained with four latent-CoT methods.
Coconut replaces the steps of a written solution with latent thoughts one at a time, following a curriculum \citep{hao2026traininglargelanguagemodels}.
CODI learns all latent thoughts at once by self-distillation from a teacher that reasons in text \citep{shen2025codicompressingchainofthoughtcontinuous}.
SIM-CoT adds a loss that aligns each latent thought with the corresponding solution step and can be combined with either of them \citep{wei2025simcotsupervisedimplicitchainofthought}; we call the two combinations SIM-CoT (Coconut) and SIM-CoT (CODI).

\begin{figure}[t]
  \centering
  \includegraphics[width=\columnwidth]{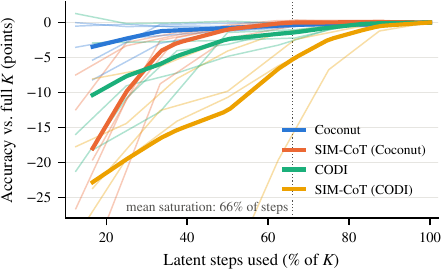}
  \caption{Accuracy when only part of the $K$ latent steps is used, relative to full-$K$ accuracy (averaged over the four main test sets). Thin lines: the 20 models. Thick lines: mean per method. Dotted line: mean saturation point, where accuracy first comes within 0.5 points of full $K$ (66\% of the steps).}
  \label{fig:acc_vs_k}
\end{figure}

\paragraph{Accuracy before step $K$.}
Most models need fewer than $K$ steps, but how many they need differs widely across models.
We stopped each of the 20 models of Section~\ref{sec:setup} after $k = 1, \dots, K$ steps and measured accuracy on the four main test sets (Figure~\ref{fig:acc_vs_k}).
We call the first step at which accuracy comes within 0.5 points of its full-$K$ value the \emph{saturation point}; on average, it lies at 66\% of the $K$ steps, so accuracy typically saturates well before step $K$.
Gemma-4-E2B Coconut and Qwen3.5-0.8B CODI reach it after one step, whereas the SIM-CoT (CODI) models we trained reach it only after 6 to 8 of their 8 steps.
Thirteen of the 20 models are most accurate at $k = K$, but 11 of them reach their saturation point earlier, after which their remaining steps add at most 0.5 points.

\paragraph{Per-question stopping.}
The saturation point is defined on accuracy averaged over all questions, but individual questions settle their answers at different steps.
The simplest way to use the saturation point is a fixed $k$ chosen for each model on validation data, which stops every question at the same step; it reduces latent steps by only 19\% (Section~\ref{sec:results}).
By contrast, an oracle that sees the answers of all $K$ steps could stop each question once its answer no longer changes, giving exactly the full-$K$ answers with 58\% fewer latent steps.
A stopping rule should therefore decide for each question when to stop; \method{} does this with a linear gate (Section~\ref{sec:method}).

\section{Method}
\label{sec:method}

\method{} adds a stopping gate to a frozen latent-CoT model (Figure~\ref{fig:overview}).
After each latent step, the gate reads the latent thought $z_k$ and estimates whether the answer is ready.

\paragraph{Gate.}
The gate is a logistic regression on the latent thought,
\begin{equation}
  p_k = \sigma\!\left(w^\top \tilde{z}_k + b\right), \qquad w \in \mathbb{R}^d,\; b \in \mathbb{R},
  \label{eq:gate}
\end{equation}
where $\tilde{z}_k$ is $z_k$ standardized per dimension with the mean and standard deviation of the latent thoughts used for training.
We keep the gate linear because larger gates, with one gate per step or an MLP, did not improve accuracy (Section~\ref{sec:analysis}).
The standardization can be folded into $w$ and $b$, so the gate has $d{+}1$ parameters.
The same gate is used at every step and does not receive $k$ as input.

\paragraph{Labels.}
Training questions in GSM8K-Aug come with reference solutions of $N$ steps, where $N$ is the number of equations.
Coconut and SIM-CoT train latent steps to follow solution steps, and CODI distills the full solution into the latent steps without aligning individual steps.
We therefore label step $k$ as ready to stop when it comes after the last solution step,
\begin{equation}
  y_k = \mathbf{1}[k > N].
  \label{eq:label}
\end{equation}
This label comes with the training data and does not require checking the model's own answers.
Although CODI does not align individual steps, the gate's output rises at the end of the reference solution for all four methods (Section~\ref{sec:analysis}).
Appendix~\ref{app:alt} compares this label with one built from the model's own answers.

\paragraph{Training.}
We run the frozen model on training questions, collect $z_1, \dots, z_K$ for each question, and fit Eq.~\eqref{eq:gate} on all (question, step) pairs with binary cross-entropy.
Positive examples are weighted by the ratio of negatives to positives, which is computed from the data and not tuned.
Section~\ref{sec:setup} gives the training settings.

\paragraph{Stopping rule.}
At inference, the model computes $p_k$ after each step and stops at
\begin{equation}
  \hat{k}(x) = \min\{k : p_k > \tau\}, \quad \text{or } K \text{ if no such } k,
  \label{eq:stop}
\end{equation}
and returns $\hat{a}_{\hat{k}(x)}(x)$.
The gate costs one dot product per step, or $2(d{+}1)$ FLOPs.

\paragraph{Threshold selection.}
A larger $\tau$ stops later and preserves more accuracy, and a smaller $\tau$ removes more steps.
We select $\tau$ for each model on the validation set.
Let $A(\tau)$ be the validation accuracy of \method{} with threshold $\tau$ and $A_K$ that of the full-$K$ model.
We first take
\begin{equation}
  \hat{\tau} = \arg\max_{\tau \in \mathcal{T}} A(\tau),
\end{equation}
breaking ties toward fewer steps, where $\mathcal{T} = \{0.01, 0.02, \dots, 0.99, 0.995, 0.999\}$.
We then impose an \emph{accuracy constraint} relative to the full-$K$ model:
\begin{equation}
  \tau^{\star} =
  \begin{cases}
    \hat{\tau} & \text{if } A(\hat{\tau}) \geq A_K - \delta,\\
    \arg\max_{\tau \in \mathcal{T}^{+}} A(\tau) & \text{otherwise},
  \end{cases}
\end{equation}
with the extended grid $\mathcal{T}^{+} = \mathcal{T} \cup \{1{-}10^{-4}, 1{-}10^{-5}, 1{-}10^{-6}, \infty\}$, where $\tau = \infty$ disables early stopping.
The constraint is a fallback for models whose accuracy does not saturate before step $K$, so that stopping early only lowers their accuracy; on such models, \method{} may keep all $K$ steps.
The tolerance $\delta$ is a hyperparameter, which we set to 1 point for all models.

\section{Experimental Setup}
\label{sec:setup}

\begin{table*}[t]
  \centering
  \small
  \setlength{\tabcolsep}{5pt}
  \begin{tabular}{llcccccc}
    \toprule
    & & \multicolumn{2}{c}{Accuracy (\%)} & \multicolumn{2}{c}{Latent steps} & \multicolumn{2}{c}{Saved by \method{}} \\
    \cmidrule(lr){3-4} \cmidrule(lr){5-6} \cmidrule(lr){7-8}
    Backbone & Method & Full $K$ & \method{} & Full $K$ & \method{} & Steps & Latency \\
    \midrule
    Qwen3.5-0.8B & Coconut          & 40.14 & 39.32 & 8 & 4.79 & 40\% & 21\% \\
                 & SIM-CoT (Coconut) & 45.31 & 45.02 & 8 & 5.04 & 37\% & 19\% \\
                 & CODI             & 44.46 & 44.46 & 8 & 4.08 & 49\% & 26\% \\
                 & SIM-CoT (CODI)    & 43.43 & 43.45 & 8 & 8.00 & 0\% & 0\% \\
    \midrule
    Gemma-4-E2B  & Coconut          & 47.44 & 46.87 & 8 & 2.19 & 73\% & 39\% \\
                 & SIM-CoT (Coconut) & 49.68 & 48.90 & 8 & 4.97 & 38\% & 21\% \\
                 & CODI             & 55.50 & 54.91 & 8 & 6.12 & 23\% & 13\% \\
                 & SIM-CoT (CODI)    & 58.38 & 58.38 & 8 & 8.00 & 0\% & 0\% \\
    \midrule
    Ministral-3-3B & Coconut          & 39.22 & 37.59 & 8 & 3.18 & 60\% & 32\% \\
                   & SIM-CoT (Coconut) & 43.86 & 43.28 & 8 & 4.81 & 40\% & 21\% \\
                   & CODI             & 59.32 & 58.91 & 8 & 5.89 & 26\% & 14\% \\
                   & SIM-CoT (CODI)    & 58.01 & 58.01 & 8 & 8.00 & 0\% & 0\% \\
    \midrule
    GPT-2        & Coconut          & 25.80 & 25.83 & 6 & 4.55 & 24\% & 18\% \\
                 & SIM-CoT (Coconut) & 42.24 & 42.34 & 6 & 4.14 & 31\% & 22\% \\
                 & CODI\pub          & 46.91 & 46.52 & 6 & 5.04 & 16\% & 9\% \\
                 & SIM-CoT (CODI)\pub & 47.09 & 46.26 & 6 & 4.78 & 20\% & 9\% \\
    \midrule
    Llama-3.2-1B & Coconut          & 46.39 & 46.33 & 6 & 4.80 & 20\% & 11\% \\
                 & SIM-CoT (Coconut) & 46.40 & 47.03 & 6 & 3.46 & 42\% & 22\% \\
                 & CODI\pub          & 56.65 & 56.61 & 6 & 4.63 & 23\% & 8\% \\
                 & SIM-CoT (CODI)\pub & 56.68 & 56.68 & 6 & 3.79 & 37\% & 14\% \\
    \midrule
    \multicolumn{2}{l}{Average (20 models)} & 47.64 & 47.33 & 7.20 & 5.01 & 30\% & 16\% \\
    \bottomrule
  \end{tabular}
  \caption{\method{} on 20 frozen latent-CoT models. Accuracy and latent steps are averaged over GSM8K, GSM-Hard, SVAMP and MultiArith; per-set results are in Table~\ref{tab:full}. Savings are relative to full $K$; latency is measured end to end (Section~\ref{sec:setup}). \pub: public checkpoint. For the three SIM-CoT (CODI) models we trained, the accuracy constraint leads to $\tau \geq 1{-}10^{-4}$.}
  \label{tab:main}
\end{table*}

\paragraph{Models.}
We apply \method{} to 20 frozen latent-CoT models, which combine five backbones with four methods.
GPT-2 (124M) and Llama-3.2-1B \citep{grattafiori2024llama3herdmodels} are the backbones used in prior latent-CoT work, and we run them with $K = 6$.
We add three recent backbones, Qwen3.5-0.8B, Gemma-4-E2B and Ministral-3-3B, with $K = 8$.
The four methods are Coconut, CODI, SIM-CoT (Coconut) and SIM-CoT (CODI) (Section~\ref{sec:background}).
We trained 16 of the models once each on GSM8K-Aug \citep{deng2023implicitchainthoughtreasoning}, following the training procedure of each method (Appendix~\ref{app:hparams} gives the details and model identifiers).
For GPT-2 and Llama-3.2-1B, the CODI and SIM-CoT (CODI) models are public checkpoints released by the original authors (marked \pub).

\paragraph{Data and gate training.}
Gates are trained on 20k questions sampled from the GSM8K-Aug training set (385,620 questions), with Adam (learning rate 0.05, weight decay $10^{-4}$) for 300 full-batch epochs.
On one RTX 4090, training a gate, including extracting the latent thoughts, takes about 5 minutes for GPT-2 and 8 minutes for Llama-3.2-1B.
The threshold is chosen on the 500-question validation set of GSM8K-Aug.
We test on GSM8K (1,319 questions; \citealp{cobbe2021trainingverifierssolvemath}) and on three out-of-distribution sets used in latent-CoT work: GSM-Hard (1,319; \citealp{gao2023palprogramaidedlanguagemodels}), SVAMP (1,000; \citealp{patel-etal-2021-nlp}) and the 180-question test split of MultiArith \citep{roy-roth-2015-solving}.
We call these the four main test sets.
Three more test sets are not used for any design choice: ASDiv with numeric answers (2,159; \citealp{miao-etal-2020-diverse}), AddSub (395; \citealp{hosseini-etal-2014-learning}) and SingleEq (508; \citealp{koncel-kedziorski-etal-2015-parsing}).
For AddSub and SingleEq, we use the versions released by \citet{kojima2023largelanguagemodelszeroshot}.

\paragraph{Metrics.}
We report accuracy (exact match of the numeric answer), the mean number of latent steps, the reduction in steps relative to $K$, and latency.
Unless stated otherwise, all are averaged over the four main test sets.
Latency is measured end to end on one RTX 4090 with batch size 1, with the gate inside the decoding loop, and includes encoding the question and decoding the answer (Appendix~\ref{app:hparams}).

\paragraph{Baselines.}
\emph{Full $K$} runs all steps.
\emph{Fixed $k$} stops every question after the same number of steps $k$, chosen for each model on validation data with ties broken toward fewer steps.
We compare with LWTS \citep{ning2025learningstopadaptivelatent} using its official LWTS-SFT and LWTS-RL checkpoints on Llama-3.2-1B.
We also compare with ReMi on GPT-2 and Llama-3.2-1B, the two backbones evaluated in its paper; we re-implemented it because no code is available (Appendix~\ref{app:remi}).

\begin{table}[t]
  \centering
  \small
  \setlength{\tabcolsep}{3.5pt}
  \begin{tabular}{lrccccc}
    \toprule
    & & & \multicolumn{2}{c}{\method{}} & \multicolumn{2}{c}{Fixed $k$} \\
    \cmidrule(lr){4-5} \cmidrule(lr){6-7}
    Test set & $n$ & Full $K$ & Acc & Saved & Acc & Saved \\
    \midrule
    GSM8K      & 1,319 & 42.27 & 41.83 & 21\% & 42.43 & 19\% \\
    GSM-Hard   & 1,319 & 10.42 & 10.34 & 20\% & 10.36 & 19\% \\
    \midrule
    SVAMP      & 1,000 & 51.98 & 52.20 & 42\% & 52.06 & 19\% \\
    MultiArith &   180 & 85.92 & 84.97 & 36\% & 85.53 & 19\% \\
    ASDiv      & 2,159 & 63.49 & 63.43 & 44\% & 63.56 & 19\% \\
    AddSub     &   395 & 56.99 & 57.49 & 48\% & 57.03 & 19\% \\
    SingleEq   &   508 & 72.72 & 72.96 & 48\% & 72.86 & 19\% \\
    \bottomrule
  \end{tabular}
  \caption{Accuracy (\%) and saved latent steps on seven test sets, averaged over the 20 models. Fixed $k$ uses one step count per model, chosen on validation data. Top: GSM8K and its harder variant. Bottom: easier test sets, on which full-$K$ accuracy is higher than on GSM8K; ASDiv, AddSub and SingleEq were not used for any choice.}
  \label{tab:generalization}
\end{table}

\begin{table*}[t]
  \centering
  \small
  \setlength{\tabcolsep}{4.5pt}
  \resizebox{\textwidth}{!}{%
  \begin{tabular}{llcccccccc}
    \toprule
    Backbone & Method & GSM8K & GSM-Hard & SVAMP & MultiArith & Avg (steps) & Extra training & Backbone updated & Added parameters \\
    \midrule
    \multicolumn{10}{l}{\emph{LWTS (official checkpoints)}} \\
    Llama-3.2-1B & LWTS-SFT, full $K$ & 49.73 & 11.68 & 55.70 & 98.89 & 54.00 (6.00) & -- & -- & -- \\
     & LWTS-RL & 48.82 & 11.37 & 55.50 & 93.33 & 52.26 (1.46) & $\approx$60 A100-h & yes & 4,098 \\
     & LWTS-SFT + \method{} & 49.66 & 11.60 & 56.40 & 98.89 & 54.14 (4.89) & 8 min & no & 2,049 \\
    \midrule
    \multicolumn{10}{l}{\emph{ReMi (SIM-CoT (Coconut) models)}} \\
    Llama-3.2-1B & SIM-CoT, full $K$ & 38.97 & 8.87 & 50.00 & 87.78 & 46.40 (6.00) & -- & -- & -- \\
     & ReMi & 31.31 & 6.97 & 45.70 & 78.33 & 40.58 (2.50) & 42.9 GPU-h & yes & 1,050,114 \\
     & SIM-CoT + \method{} & 38.97 & 8.95 & 50.20 & 90.00 & 47.03 (3.46) & 8 min & no & 2,049 \\
    GPT-2 ($K = 5$) & SIM-CoT, full $K$ & 36.09 & 7.81 & 38.00 & 89.44 & 42.84 (5.00) & -- & -- & -- \\
     & ReMi & 32.45 & 6.60 & 35.30 & 84.44 & 39.70 (2.53) & 21.2 GPU-h & yes & 148,034 \\
     & SIM-CoT + \method{} & 36.09 & 7.81 & 38.30 & 88.89 & 42.77 (3.98) & 5 min & no & 1,537 \\
    \bottomrule
  \end{tabular}}
  \caption{Comparison with LWTS and ReMi. Accuracy in \%, mean latent steps in parentheses. LWTS-RL continues training LWTS-SFT with reinforcement learning to emit a stop decision, and ReMi trains an exit head jointly with the backbone; \method{} adds a gate to the frozen base model. The LWTS-RL training time is taken from the official LWTS repository (about 60 hours on one A100-80GB, after LWTS-SFT training); ReMi and \method{} are trained on one RTX 4090.}
  \label{tab:lwts}
\end{table*}

\section{Results}
\label{sec:results}

\begin{table}[t]
  \centering
  \small
  \setlength{\tabcolsep}{5pt}
  \begin{tabular}{lccccc}
    \toprule
    Reference steps $N$ & 1 & 2 & 3 & 4 & $\geq$5 \\
    Questions & 83 & 357 & 364 & 290 & 225 \\
    \midrule
    $K = 8$ (9 models) & 4.26 & 4.35 & 5.25 & 6.00 & 6.56 \\
    $K = 6$ (8 models) & 4.18 & 4.29 & 5.03 & 5.59 & 5.84 \\
    \bottomrule
  \end{tabular}
  \caption{Mean stopping step of \method{} on the GSM8K test set, by the number of steps $N$ in the reference solution. The three SIM-CoT (CODI) models we trained, on which \method{} does not stop early, are excluded. Per model, the Spearman correlation between stopping step and $N$ ranges from 0.33 to 0.75 (median 0.63).}
  \label{tab:stop_by_n}
\end{table}

\begin{table*}[t]
  \centering
  \small
  \setlength{\tabcolsep}{6pt}
  \begin{tabular}{lcccc}
    \toprule
    Variant & Acc & Worst & Saved & $\Delta$ vs.\ \method{} \\
    \midrule
    \multicolumn{5}{l}{\emph{Threshold rule (20 models)}} \\
    \method{} & 47.33 & $-1.63$ & 30\% & -- \\
    \quad w/o gate (= full $K$) & 47.64 & 0.00 & -- & $+0.31$ {\scriptsize[$+0.16$, $+0.46$]} \\
    \quad Youden's $J$ instead of accuracy & 42.94 & $-35.79$ & 51\% & $-4.39$ {\scriptsize[$-4.63$, $-4.16$]} \\
    \quad w/o accuracy constraint & 46.65 & $-9.04$ & 33\% & $-0.69$ {\scriptsize[$-0.80$, $-0.57$]} \\
    \midrule
    \multicolumn{5}{l}{\emph{Sharing across steps (20 models, 5k-question gates)}} \\
    \method{}: one gate for all steps & 47.35 & $-1.54$ & 28\% & -- \\
    \quad one gate per step & 47.24 & $-3.68$ & 31\% & $-0.11$ {\scriptsize[$-0.25$, $+0.02$]} \\
    \midrule
    \multicolumn{5}{l}{\emph{Capacity (Qwen3.5-0.8B, 4 methods, 5k-question gates)}} \\
    \method{}: linear ($d{+}1$) & 43.10 & $-0.78$ & 33\% & -- \\
    \quad MLP, 64 hidden units & 42.43 & $-2.57$ & 42\% & $-0.67$ {\scriptsize[$-1.02$, $-0.35$]} \\
    \quad MLP, 256 hidden units & 42.71 & $-1.07$ & 42\% & $-0.39$ {\scriptsize[$-0.64$, $-0.16$]} \\
    \bottomrule
  \end{tabular}
  \caption{Ablations. Acc: accuracy (\%) averaged over the four main test sets. Worst: largest accuracy drop of a single model relative to full $K$. Saved: share of latent steps removed. $\Delta$: accuracy difference from the \method{} row of the same block [95\% CI]. The lower two blocks refit all gates, including ours, on 5k training questions. Full $K$: 47.64\% / 7.20 steps (20 models), 43.33\% / 8.00 steps (Qwen3.5-0.8B).}
  \label{tab:ablation}
\end{table*}

\paragraph{Main results.}
\method{} shortens latent reasoning at little cost in accuracy (Table~\ref{tab:main}).
On average over the 20 models, it reduces latent steps from 7.20 to 5.01 (30\%), while accuracy drops by 0.31 points, from 47.64 to 47.33.
Nineteen of the 20 models lose less than one point; the largest drop, on Ministral-3-3B Coconut ($-1.63$), comes mostly from MultiArith.
End-to-end latency falls by 16\%, about half the step reduction, because encoding the question and decoding the answer are not shortened.

The savings vary widely across models, from 73\% on Gemma-4-E2B Coconut to none on the three SIM-CoT (CODI) models we trained.
On these three models, the accuracy constraint effectively disables early stopping.
The public SIM-CoT (CODI) checkpoints for GPT-2 and Llama-3.2-1B, by contrast, save 20\% and 37\% of their steps.
Section~\ref{sec:analysis} relates these differences to how early the accuracy of each model saturates.

\paragraph{Other test sets.}
\method{} removes more steps on easier test sets, although its gates and thresholds come only from GSM8K-Aug (Table~\ref{tab:generalization}).
On GSM8K and GSM-Hard, it reduces latent steps by about as much as the best fixed step count (21\% and 20\% vs.\ 19\%).
On the five easier test sets (SVAMP, MultiArith, ASDiv, AddSub and SingleEq), it reduces latent steps by 36\% to 48\%, whereas a fixed $k$, chosen once on the validation set, stays at 19\% on every test set.
On all seven test sets, the accuracy of \method{} is within 0.6 points of fixed $k$.
Stopping each question separately also helps at a matched budget.
A single fixed $k$ with the same average number of steps as \method{} is 0.39 points less accurate than \method{} across the seven sets (Appendix~\ref{app:fixedk}).
Removing near-duplicate questions from ASDiv and SingleEq does not change these results (Appendix~\ref{app:dedup}).

\begin{figure}[t]
  \centering
  \includegraphics[width=\columnwidth]{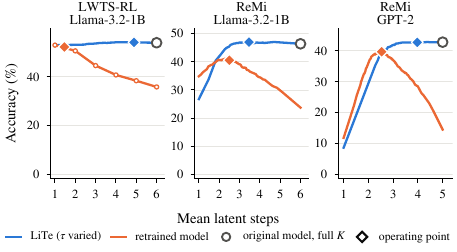}
  \caption{Accuracy against the mean number of latent steps (four main test sets). Blue: \method{} on the original model, with $\tau$ varied. Orange: the retrained model, with ReMi's exit threshold varied; LWTS-RL does not expose stop probabilities, so it is run with a fixed number of steps (dots). Diamonds: operating points in Table~\ref{tab:lwts}. Circle: the original model at full $K$.}
  \label{fig:matched}
\end{figure}

\paragraph{Comparison with LWTS and ReMi.}
\method{} loses less accuracy than both baselines, which retrain the backbone.
On Llama-3.2-1B, LWTS-RL stops after 1.46 steps on average and is 1.74 points less accurate than LWTS-SFT, the model it is trained from (Table~\ref{tab:lwts}).
\method{} applied to the frozen LWTS-SFT model uses 4.89 of 6 steps without losing accuracy (54.14 vs.\ 54.00).
Its gate trains in 8 minutes on one RTX 4090, whereas LWTS-RL requires about 60 A100-hours of reinforcement learning.
Against ReMi, \method{} again keeps full-$K$ accuracy, whereas ReMi loses 3 to 6 points (Table~\ref{tab:lwts}).
This advantage does not come from using more steps (Figure~\ref{fig:matched}).
Given as many steps as \method{}, the retrained models are 10 to 15 points less accurate, because their accuracy falls after the first few steps.
At the baselines' own step counts, \method{} is about as accurate as LWTS-RL and ReMi on GPT-2 and 5.0 points more accurate than ReMi on Llama-3.2-1B (Appendix~\ref{app:remi}).
Stopping rules that need no training remove fewer steps, and those that decode a trial answer at every step are slower than full $K$ (Appendix~\ref{app:alt}).

\section{Analysis}
\label{sec:analysis}

\begin{figure}[t]
  \centering
  \includegraphics[width=\columnwidth]{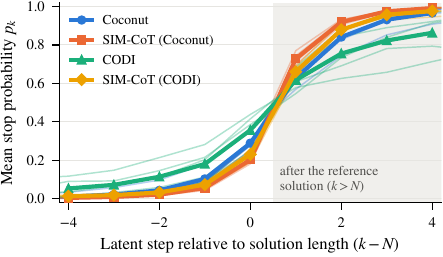}
  \caption{Mean stop probability $p_k$ on the GSM8K test set, by the position of step $k$ relative to the number of steps $N$ in the reference solution. Thin lines: the 20 models. Thick lines: mean per method. The shaded area is where the training label is 1.}
  \label{fig:p_vs_kN}
\end{figure}

\paragraph{The gate tracks the end of the reference solution.}
The gate sees only the latent thought $z_k$; it receives neither $k$ nor $N$.
Yet Figure~\ref{fig:p_vs_kN} shows that its output on unseen test questions rises sharply at the end of the reference solution.
For all four methods, the mean stop probability is at most 0.11 two steps before the end and above 0.6 one step after it.
As a result, questions with longer solutions receive more steps (Table~\ref{tab:stop_by_n}).
With $K = 8$, the mean stopping step rises from 4.3 for one-step questions to 6.6 for questions with five or more steps.

\paragraph{Why stopping early costs little accuracy.}
Early stops fall mostly on questions whose answer has already settled or whose full-$K$ answer is wrong.
Across the 20 models and the four main test sets, \method{} stops before step $K$ on 60\% of the questions, and 82\% of these early stops give the full-$K$ answer.
Of the answers that do change, 86\% change from one wrong answer to another; the rest go both ways (658 from right to wrong, 531 from wrong to right).
When the full-$K$ answer is correct, an early stop changes it in only 3.8\% of cases (17 models that stop early), so early stopping rarely turns a correct answer into a wrong one.

\begin{figure}[t]
  \centering
  \includegraphics[width=\columnwidth]{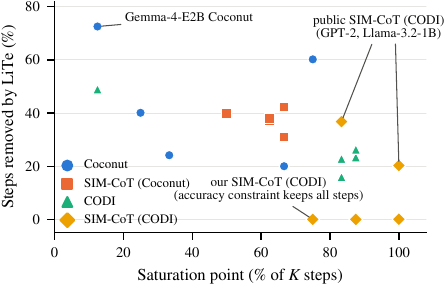}
  \caption{Saturation point of each model (Figure~\ref{fig:acc_vs_k}) against the share of latent steps that \method{} removes on the four main test sets. Each point is one of the 20 models.}
  \label{fig:sat_vs_saving}
\end{figure}

\paragraph{Which models benefit.}
\method{} removes more steps from models whose accuracy saturates early (Figure~\ref{fig:sat_vs_saving}).
Gemma-4-E2B Coconut saturates after one step, and \method{} removes 73\% of its steps.
The three SIM-CoT (CODI) models we trained do not benefit.
Their gate outputs track $N$ as in Figure~\ref{fig:p_vs_kN}, but their answers are not ready when the reference solution ends.
Stopping every GSM8K question at step $N{+}1$ costs these models 8 to 39 points, compared with 2 to 5 points for the public GPT-2 and Llama-3.2-1B SIM-CoT (CODI) checkpoints.

\paragraph{Ablations.}
In Table~\ref{tab:ablation}, we vary one component of \method{} at a time.
Because our goal is to preserve full-$K$ accuracy, we compare the variants by their average and worst-case accuracy drop.

\emph{Threshold rule.}
Standard rules for choosing a classifier threshold make \method{} stop far too early.
Youden's $J$, which balances true and false positive rates on the step labels, removes 51\% of the steps but loses 4.70 points on average and 35.79 points on the worst model.
Such rules optimize how well the step labels are predicted, whereas accuracy depends on whether the answer changes.
A fixed $\tau = 0.5$ behaves the same way (Appendix~\ref{app:tau}).

\emph{Accuracy constraint.}
The constraint prevents large drops on models whose accuracy keeps rising until step $K$.
Without it, \method{} removes 3 percentage points more steps, but the average drop grows from 0.31 to 0.99 points and Ministral-3-3B SIM-CoT (CODI) loses 9.04 points.
The tolerance $\delta$ has little effect (Appendix~\ref{app:tau}).

\emph{Gate design.}
Among the designs we tried, the shared linear gate loses the least accuracy; it is also the cheapest to train and can be attached to an existing model without changing it.
A separate gate for each step uses $K$ times as many parameters, is 0.11 points less accurate than the shared gate, and more than doubles the worst-case drop.
MLP gates with 64 or 256 hidden units remove more steps (42\% instead of 33\%) but are 0.67 and 0.39 points less accurate on Qwen3.5-0.8B, respectively.

\section{Conclusion}
\label{sec:conclusion}

Latent-CoT models run the same number of latent steps for every question, although their answers settle earlier and at different steps.
We showed that a linear probe on the latent thoughts of a frozen model can decide when to stop.
The probe is trained with labels derived from the length of reference solutions.
It is attached to an existing checkpoint without changing the backbone, so it works as a plug-and-play component for latent-CoT models.
Across 20 models, it reduces latent steps while keeping accuracy close to that of the original models, and it removes more steps on easier test sets.
It saves almost nothing on models whose answers are not ready when the reference solution ends.
Labels closer to the step at which each answer settles could extend it to such models.

\section*{Limitations}

\paragraph{Scope.}
We evaluate on arithmetic word problems with backbones of at most a few billion parameters and $K \leq 8$.
Our labels require training data whose reference solutions are split into countable steps; tasks without such annotations would need another label source.

\paragraph{Variance.}
We trained each of our 16 latent-CoT models once, so we cannot report how much the results would vary across training runs.
Appendix~\ref{app:stats} instead reports intervals that resample models and test questions.

\paragraph{Savings are not guaranteed.}
\method{} saves almost nothing on three of the 20 models (Section~\ref{sec:analysis}).
The accuracy constraint is enforced on 500 validation questions and does not guarantee the same accuracy on new data (Appendix~\ref{app:tau}).

\paragraph{Baselines.}
ReMi has no public code, so we re-implemented it from its paper, and our numbers may differ from those of the original implementation.
We compare with LWTS on Llama-3.2-1B, the backbone for which official checkpoints are available.
Its training time is taken from its repository and refers to A100 GPUs, whereas ReMi and \method{} were trained on one RTX 4090.

\bibliography{custom}

@inproceedings{hao2026traininglargelanguagemodels,
      title={Training Large Language Models to Reason in a Continuous Latent Space},
      author={Shibo Hao and Sainbayar Sukhbaatar and DiJia Su and Xian Li and Zhiting Hu and Jason Weston and Yuandong Tian},
      booktitle={Second Conference on Language Modeling},
      year={2025},
      url={https://openreview.net/forum?id=Itxz7S4Ip3},
}

@inproceedings{shen2025codicompressingchainofthoughtcontinuous,
    title = "{CODI}: Compressing Chain-of-Thought into Continuous Space via Self-Distillation",
    author = "Shen, Zhenyi  and Yan, Hanqi  and Zhang, Linhai  and Hu, Zhanghao  and Du, Yali  and He, Yulan",
    editor = "Christodoulopoulos, Christos  and Chakraborty, Tanmoy  and Rose, Carolyn  and Peng, Violet",
    booktitle = "Proceedings of the 2025 Conference on Empirical Methods in Natural Language Processing",
    month = nov,
    year = "2025",
    address = "Suzhou, China",
    publisher = "Association for Computational Linguistics",
    url = "https://aclanthology.org/2025.emnlp-main.36/",
    doi = "10.18653/v1/2025.emnlp-main.36",
    pages = "677--693",
}

@inproceedings{wei2025simcotsupervisedimplicitchainofthought,
      title={{SIM-CoT}: Supervised Implicit Chain-of-Thought},
      author={Xilin Wei and Xiaoran Liu and Yuhang Zang and Xiaoyi Dong and Yuhang Cao and Jiaqi Wang and Xipeng Qiu and Dahua Lin},
      booktitle={The Fourteenth International Conference on Learning Representations},
      year={2026},
      url={https://openreview.net/forum?id=6YRJ4jmVQl},
}

@misc{deng2023implicitchainthoughtreasoning,
      title={Implicit Chain of Thought Reasoning via Knowledge Distillation}, 
      author={Yuntian Deng and Kiran Prasad and Roland Fernandez and Paul Smolensky and Vishrav Chaudhary and Stuart Shieber},
      year={2023},
      eprint={2311.01460},
      archivePrefix={arXiv},
      primaryClass={cs.CL},
      url={https://arxiv.org/abs/2311.01460}, 
}

@misc{deng2024explicitcotimplicitcot,
      title={From Explicit {CoT} to Implicit {CoT}: Learning to Internalize {CoT} Step by Step}, 
      author={Yuntian Deng and Yejin Choi and Stuart Shieber},
      year={2024},
      eprint={2405.14838},
      archivePrefix={arXiv},
      primaryClass={cs.CL},
      url={https://arxiv.org/abs/2405.14838}, 
}

@misc{ning2025learningstopadaptivelatent,
      title={Learning When to Stop: Adaptive Latent Reasoning via Reinforcement Learning}, 
      author={Alex Ning and Yen-Ling Kuo and Gabe Gomes},
      year={2025},
      eprint={2511.21581},
      archivePrefix={arXiv},
      primaryClass={cs.LG},
      url={https://arxiv.org/abs/2511.21581}, 
}

@misc{sheshanarayana2026thinkinglatentsadaptiveanchor,
      title={Thinking in Latents: Adaptive Anchor Refinement for Implicit Reasoning in {LLMs}}, 
      author={Disha Sheshanarayana and Rajat Subhra Pal and Manjira Sinha and Tirthankar Dasgupta},
      year={2026},
      eprint={2603.15051},
      archivePrefix={arXiv},
      primaryClass={cs.CL},
      url={https://arxiv.org/abs/2603.15051}, 
}

@inproceedings{schuster2022confidentadaptivelanguagemodeling,
 author = {Schuster, Tal and Fisch, Adam and Gupta, Jai and Dehghani, Mostafa and Bahri, Dara and Tran, Vinh and Tay, Yi and Metzler, Donald},
 booktitle = {Advances in Neural Information Processing Systems},
 doi = {10.52202/068431-1269},
 editor = {S. Koyejo and S. Mohamed and A. Agarwal and D. Belgrave and K. Cho and A. Oh},
 pages = {17456--17472},
 publisher = {Curran Associates, Inc.},
 title = {Confident Adaptive Language Modeling},
 url = {https://proceedings.neurips.cc/paper_files/paper/2022/file/6fac9e316a4ae75ea244ddcef1982c71-Paper-Conference.pdf},
 volume = {35},
 year = {2022}
}

@inproceedings{yang2025dynamicearlyexitreasoning,
      title={Dynamic Early Exit in Reasoning Models},
      author={Chenxu Yang and Qingyi Si and Yongjie Duan and Zheliang Zhu and Chenyu Zhu and Qiaowei Li and Minghui Chen and Zheng Lin and Weiping Wang},
      booktitle={The Fourteenth International Conference on Learning Representations},
      year={2026},
      url={https://openreview.net/forum?id=NpU7ZXafRi},
}

@inproceedings{zhou2020bertlosespatiencefast,
 author = {Zhou, Wangchunshu and Xu, Canwen and Ge, Tao and McAuley, Julian and Xu, Ke and Wei, Furu},
 booktitle = {Advances in Neural Information Processing Systems},
 editor = {H. Larochelle and M. Ranzato and R. Hadsell and M.F. Balcan and H. Lin},
 pages = {18330--18341},
 publisher = {Curran Associates, Inc.},
 title = {{BERT} Loses Patience: Fast and Robust Inference with Early Exit},
 url = {https://proceedings.neurips.cc/paper_files/paper/2020/file/d4dd111a4fd973394238aca5c05bebe3-Paper.pdf},
 volume = {33},
 year = {2020}
}

@inproceedings{wu2025thoughtcalibrationefficientconfident,
    title = "Thought calibration: Efficient and confident test-time scaling",
    author = "Wu, Menghua  and
      Zhou, Cai  and
      Bates, Stephen  and
      Jaakkola, Tommi",
    editor = "Christodoulopoulos, Christos  and
      Chakraborty, Tanmoy  and
      Rose, Carolyn  and
      Peng, Violet",
    booktitle = "Proceedings of the 2025 Conference on Empirical Methods in Natural Language Processing",
    month = nov,
    year = "2025",
    address = "Suzhou, China",
    publisher = "Association for Computational Linguistics",
    url = "https://aclanthology.org/2025.emnlp-main.722/",
    doi = "10.18653/v1/2025.emnlp-main.722",
    pages = "14291--14305",
    ISBN = "979-8-89176-332-6"
}

@inproceedings{zhang2025reasoningmodelsknowtheyre,
      title={Reasoning Models Know When They're Right: Probing Hidden States for Self-Verification},
      author={Anqi Zhang and Yulin Chen and Jane Pan and Chen Zhao and Aurojit Panda and Jinyang Li and He He},
      booktitle={Second Conference on Language Modeling},
      year={2025},
      url={https://openreview.net/forum?id=O6I0Av7683},
}

@inproceedings{akgul2025lynxlearningdynamicexits,
      title={{LYNX}: Learning Dynamic Exits for Confidence-Controlled Reasoning},
      author={{\"O}mer Faruk Akg{\"u}l and Yusuf Hakan Kalayc{\i} and Rajgopal Kannan and Willie Neiswanger and Viktor Prasanna},
      booktitle={Advances in Neural Information Processing Systems},
      year={2026},
      url={https://openreview.net/forum?id=rSKYIHN4OX},
}

@misc{graves2017adaptivecomputationtimerecurrent,
      title={Adaptive Computation Time for Recurrent Neural Networks}, 
      author={Alex Graves},
      year={2016},
      eprint={1603.08983},
      archivePrefix={arXiv},
      primaryClass={cs.NE},
      url={https://arxiv.org/abs/1603.08983}, 
}

@misc{banino2021pondernetlearningponder,
      title={{PonderNet}: Learning to Ponder}, 
      author={Andrea Banino and Jan Balaguer and Charles Blundell},
      year={2021},
      eprint={2107.05407},
      archivePrefix={arXiv},
      primaryClass={cs.LG},
      url={https://arxiv.org/abs/2107.05407}, 
}

@inproceedings{elbayad2020depthadaptivetransformer,
      title={Depth-Adaptive Transformer},
      author={Maha Elbayad and Jiatao Gu and Edouard Grave and Michael Auli},
      booktitle={International Conference on Learning Representations},
      year={2020},
      url={https://openreview.net/forum?id=SJg7KhVKPH},
}

@inproceedings{jazbec2024fastsafeearlyexitingrisk,
      author = {Jazbec, Metod and Timans, Alexander and Had{\v{z}}i Veljkovi{\'c}, Tin and Sakmann, Kaspar and Zhang, Dan and Naesseth, Christian A. and Nalisnick, Eric},
      booktitle = {Advances in Neural Information Processing Systems},
      editor = {A. Globerson and L. Mackey and D. Belgrave and A. Fan and U. Paquet and J. Tomczak and C. Zhang},
      pages = {129825--129854},
      publisher = {Curran Associates, Inc.},
      title = {Fast yet Safe: Early-Exiting with Risk Control},
      volume = {37},
      year = {2024},
      doi = {10.52202/079017-4124},
      url = {https://proceedings.neurips.cc/paper_files/paper/2024/hash/ea5a63f7ddb82e58623693fd1f4933f7-Abstract-Conference.html},
}

@article{angelopoulos2022learntestcalibratingpredictive,
      title={Learn then Test: Calibrating Predictive Algorithms to Achieve Risk Control},
      author={Angelopoulos, Anastasios N. and Bates, Stephen and Cand{\`e}s, Emmanuel J. and Jordan, Michael I. and Lei, Lihua},
      journal={The Annals of Applied Statistics},
      volume={19},
      number={2},
      pages={1641--1662},
      year={2025},
      doi={10.1214/24-AOAS1998},
}

@inproceedings{elhoushi2024layerskipenablingearlyexit,
    title = "{L}ayer{S}kip: Enabling Early Exit Inference and Self-Speculative Decoding",
    author = "Elhoushi, Mostafa  and
      Shrivastava, Akshat  and
      Liskovich, Diana  and
      Hosmer, Basil  and
      Wasti, Bram  and
      Lai, Liangzhen  and
      Mahmoud, Anas  and
      Acun, Bilge  and
      Agarwal, Saurabh  and
      Roman, Ahmed  and
      Aly, Ahmed  and
      Chen, Beidi  and
      Wu, Carole-Jean",
    editor = "Ku, Lun-Wei  and
      Martins, Andre  and
      Srikumar, Vivek",
    booktitle = "Proceedings of the 62nd Annual Meeting of the {A}ssociation for {C}omputational {L}inguistics (Volume 1: Long Papers)",
    month = aug,
    year = "2024",
    address = "Bangkok, Thailand",
    publisher = "Association for Computational Linguistics",
    url = "https://aclanthology.org/2024.acl-long.681/",
    doi = "10.18653/v1/2024.acl-long.681",
    pages = "12622--12642",
}

@inproceedings{xin-etal-2020-deebert,
    title = "{D}ee{BERT}: Dynamic Early Exiting for Accelerating {BERT} Inference",
    author = "Xin, Ji  and
      Tang, Raphael  and
      Lee, Jaejun  and
      Yu, Yaoliang  and
      Lin, Jimmy",
    editor = "Jurafsky, Dan  and
      Chai, Joyce  and
      Schluter, Natalie  and
      Tetreault, Joel",
    booktitle = "Proceedings of the 58th Annual Meeting of the {A}ssociation for {C}omputational {L}inguistics",
    month = jul,
    year = "2020",
    address = "Online",
    publisher = "Association for Computational Linguistics",
    url = "https://aclanthology.org/2020.acl-main.204/",
    doi = "10.18653/v1/2020.acl-main.204",
    pages = "2246--2251"
}

@inproceedings{liu-etal-2020-fastbert,
    title = "{F}ast{BERT}: a Self-distilling {BERT} with Adaptive Inference Time",
    author = "Liu, Weijie  and
      Zhou, Peng  and
      Wang, Zhiruo  and
      Zhao, Zhe  and
      Deng, Haotang  and
      Ju, Qi",
    editor = "Jurafsky, Dan  and
      Chai, Joyce  and
      Schluter, Natalie  and
      Tetreault, Joel",
    booktitle = "Proceedings of the 58th Annual Meeting of the {A}ssociation for {C}omputational {L}inguistics",
    month = jul,
    year = "2020",
    address = "Online",
    publisher = "Association for Computational Linguistics",
    url = "https://aclanthology.org/2020.acl-main.537/",
    doi = "10.18653/v1/2020.acl-main.537",
    pages = "6035--6044"
}

@misc{alain2018understandingintermediatelayersusing,
      title={Understanding intermediate layers using linear classifier probes}, 
      author={Guillaume Alain and Yoshua Bengio},
      year={2016},
      eprint={1610.01644},
      archivePrefix={arXiv},
      primaryClass={stat.ML},
      url={https://arxiv.org/abs/1610.01644}, 
}

@inproceedings{wei2023chainofthoughtpromptingelicitsreasoning,
      author = {Wei, Jason and Wang, Xuezhi and Schuurmans, Dale and Bosma, Maarten and Ichter, Brian and Xia, Fei and Chi, Ed and Le, Quoc V. and Zhou, Denny},
      booktitle = {Advances in Neural Information Processing Systems},
      editor = {S. Koyejo and S. Mohamed and A. Agarwal and D. Belgrave and K. Cho and A. Oh},
      pages = {24824--24837},
      publisher = {Curran Associates, Inc.},
      title = {Chain-of-Thought Prompting Elicits Reasoning in Large Language Models},
      volume = {35},
      year = {2022},
      url = {https://proceedings.neurips.cc/paper_files/paper/2022/hash/9d5609613524ecf4f15af0f7b31abca4-Abstract-Conference.html},
}

@misc{cobbe2021trainingverifierssolvemath,
      title={Training Verifiers to Solve Math Word Problems}, 
      author={Karl Cobbe and Vineet Kosaraju and Mohammad Bavarian and Mark Chen and Heewoo Jun and Lukasz Kaiser and Matthias Plappert and Jerry Tworek and Jacob Hilton and Reiichiro Nakano and Christopher Hesse and John Schulman},
      year={2021},
      eprint={2110.14168},
      archivePrefix={arXiv},
      primaryClass={cs.LG},
      url={https://arxiv.org/abs/2110.14168}, 
}

@InProceedings{gao2023palprogramaidedlanguagemodels,
 title = {{PAL}: Program-aided Language Models},
 author = {Gao, Luyu and Madaan, Aman and Zhou, Shuyan and Alon, Uri and Liu, Pengfei and Yang, Yiming and Callan, Jamie and Neubig, Graham},
 booktitle = {Proceedings of the 40th International Conference on Machine Learning},
 pages = {10764--10799},
 year = {2023},
 editor = {Krause, Andreas and Brunskill, Emma and Cho, Kyunghyun and Engelhardt, Barbara and Sabato, Sivan and Scarlett, Jonathan},
 volume = {202},
 series = {Proceedings of Machine Learning Research},
 month = {23--29 Jul},
 publisher = {PMLR},
 url = {https://proceedings.mlr.press/v202/gao23f.html},
}

@inproceedings{patel-etal-2021-nlp,
    title = "Are {NLP} Models really able to Solve Simple Math Word Problems?",
    author = "Patel, Arkil  and
      Bhattamishra, Satwik  and
      Goyal, Navin",
    editor = "Toutanova, Kristina  and
      Rumshisky, Anna  and
      Zettlemoyer, Luke  and
      Hakkani-Tur, Dilek  and
      Beltagy, Iz  and
      Bethard, Steven  and
      Cotterell, Ryan  and
      Chakraborty, Tanmoy  and
      Zhou, Yichao",
    booktitle = "Proceedings of the 2021 Conference of the {N}orth {A}merican Chapter of the {A}ssociation for {C}omputational {L}inguistics: Human Language Technologies",
    month = jun,
    year = "2021",
    address = "Online",
    publisher = "Association for Computational Linguistics",
    url = "https://aclanthology.org/2021.naacl-main.168/",
    doi = "10.18653/v1/2021.naacl-main.168",
    pages = "2080--2094"
}

@inproceedings{roy-roth-2015-solving,
    title = "Solving General Arithmetic Word Problems",
    author = "Roy, Subhro  and
      Roth, Dan",
    editor = "M{\`a}rquez, Llu{\'i}s  and
      Callison-Burch, Chris  and
      Su, Jian",
    booktitle = "Proceedings of the 2015 Conference on Empirical Methods in Natural Language Processing",
    month = sep,
    year = "2015",
    address = "Lisbon, Portugal",
    publisher = "Association for Computational Linguistics",
    url = "https://aclanthology.org/D15-1202/",
    doi = "10.18653/v1/D15-1202",
    pages = "1743--1752"
}

@inproceedings{miao-etal-2020-diverse,
    title = "A Diverse Corpus for Evaluating and Developing {E}nglish Math Word Problem Solvers",
    author = "Miao, Shen-yun  and
      Liang, Chao-Chun  and
      Su, Keh-Yih",
    editor = "Jurafsky, Dan  and
      Chai, Joyce  and
      Schluter, Natalie  and
      Tetreault, Joel",
    booktitle = "Proceedings of the 58th Annual Meeting of the {A}ssociation for {C}omputational {L}inguistics",
    month = jul,
    year = "2020",
    address = "Online",
    publisher = "Association for Computational Linguistics",
    url = "https://aclanthology.org/2020.acl-main.92/",
    doi = "10.18653/v1/2020.acl-main.92",
    pages = "975--984"
}

@inproceedings{hosseini-etal-2014-learning,
    title = "Learning to Solve Arithmetic Word Problems with Verb Categorization",
    author = "Hosseini, Mohammad Javad  and
      Hajishirzi, Hannaneh  and
      Etzioni, Oren  and
      Kushman, Nate",
    editor = "Moschitti, Alessandro  and
      Pang, Bo  and
      Daelemans, Walter",
    booktitle = "Proceedings of the 2014 Conference on Empirical Methods in Natural Language Processing ({EMNLP})",
    month = oct,
    year = "2014",
    address = "Doha, Qatar",
    publisher = "Association for Computational Linguistics",
    url = "https://aclanthology.org/D14-1058/",
    doi = "10.3115/v1/D14-1058",
    pages = "523--533"
}

@article{koncel-kedziorski-etal-2015-parsing,
    title = "Parsing Algebraic Word Problems into Equations",
    author = "Koncel-Kedziorski, Rik  and
      Hajishirzi, Hannaneh  and
      Sabharwal, Ashish  and
      Etzioni, Oren  and
      Ang, Siena Dumas",
    editor = "Collins, Michael  and
      Lee, Lillian",
    journal = "Transactions of the Association for Computational Linguistics",
    volume = "3",
    year = "2015",
    address = "Cambridge, MA",
    publisher = "MIT Press",
    url = "https://aclanthology.org/Q15-1042/",
    doi = "10.1162/tacl_a_00160",
    pages = "585--597"
}

@inproceedings{kojima2023largelanguagemodelszeroshot,
      author = {Kojima, Takeshi and Gu, Shixiang Shane and Reid, Machel and Matsuo, Yutaka and Iwasawa, Yusuke},
      booktitle = {Advances in Neural Information Processing Systems},
      editor = {S. Koyejo and S. Mohamed and A. Agarwal and D. Belgrave and K. Cho and A. Oh},
      pages = {22199--22213},
      publisher = {Curran Associates, Inc.},
      title = {Large Language Models are Zero-Shot Reasoners},
      volume = {35},
      year = {2022},
      url = {https://proceedings.neurips.cc/paper_files/paper/2022/hash/8bb0d291acd4acf06ef112099c16f326-Abstract-Conference.html},
}

@misc{grattafiori2024llama3herdmodels,
      title={The {Llama} 3 Herd of Models}, 
      author={Aaron Grattafiori and Abhimanyu Dubey and Abhinav Jauhri and Abhinav Pandey and Abhishek Kadian and Ahmad Al-Dahle and Aiesha Letman and Akhil Mathur and Alan Schelten and Alex Vaughan and Amy Yang and Angela Fan and Anirudh Goyal and Anthony Hartshorn and Aobo Yang and Archi Mitra and Archie Sravankumar and Artem Korenev and Arthur Hinsvark and Arun Rao and Aston Zhang and Aurelien Rodriguez and Austen Gregerson and Ava Spataru and Baptiste Roziere and Bethany Biron and Binh Tang and Bobbie Chern and Charlotte Caucheteux and Chaya Nayak and Chloe Bi and Chris Marra and Chris McConnell and Christian Keller and Christophe Touret and Chunyang Wu and Corinne Wong and Cristian Canton Ferrer and Cyrus Nikolaidis and Damien Allonsius and Daniel Song and Danielle Pintz and Danny Livshits and Danny Wyatt and David Esiobu and Dhruv Choudhary and Dhruv Mahajan and Diego Garcia-Olano and Diego Perino and Dieuwke Hupkes and Egor Lakomkin and Ehab AlBadawy and Elina Lobanova and Emily Dinan and Eric Michael Smith and Filip Radenovic and Francisco Guzmán and Frank Zhang and Gabriel Synnaeve and Gabrielle Lee and Georgia Lewis Anderson and Govind Thattai and Graeme Nail and Gregoire Mialon and Guan Pang and Guillem Cucurell and Hailey Nguyen and Hannah Korevaar and Hu Xu and Hugo Touvron and Iliyan Zarov and Imanol Arrieta Ibarra and Isabel Kloumann and Ishan Misra and Ivan Evtimov and Jack Zhang and Jade Copet and Jaewon Lee and Jan Geffert and Jana Vranes and Jason Park and Jay Mahadeokar and Jeet Shah and Jelmer van der Linde and Jennifer Billock and Jenny Hong and Jenya Lee and Jeremy Fu and Jianfeng Chi and Jianyu Huang and Jiawen Liu and Jie Wang and Jiecao Yu and Joanna Bitton and Joe Spisak and Jongsoo Park and Joseph Rocca and Joshua Johnstun and Joshua Saxe and Junteng Jia and Kalyan Vasuden Alwala and Karthik Prasad and Kartikeya Upasani and Kate Plawiak and Ke Li and Kenneth Heafield and Kevin Stone and Khalid El-Arini and Krithika Iyer and Kshitiz Malik and Kuenley Chiu and Kunal Bhalla and Kushal Lakhotia and Lauren Rantala-Yeary and Laurens van der Maaten and Lawrence Chen and Liang Tan and Liz Jenkins and Louis Martin and Lovish Madaan and Lubo Malo and Lukas Blecher and Lukas Landzaat and Luke de Oliveira and Madeline Muzzi and Mahesh Pasupuleti and Mannat Singh and Manohar Paluri and Marcin Kardas and Maria Tsimpoukelli and Mathew Oldham and Mathieu Rita and Maya Pavlova and Melanie Kambadur and Mike Lewis and Min Si and Mitesh Kumar Singh and Mona Hassan and Naman Goyal and Narjes Torabi and Nikolay Bashlykov and Nikolay Bogoychev and Niladri Chatterji and Ning Zhang and Olivier Duchenne and Onur Çelebi and Patrick Alrassy and Pengchuan Zhang and Pengwei Li and Petar Vasic and Peter Weng and Prajjwal Bhargava and Pratik Dubal and Praveen Krishnan and Punit Singh Koura and Puxin Xu and Qing He and Qingxiao Dong and Ragavan Srinivasan and Raj Ganapathy and Ramon Calderer and Ricardo Silveira Cabral and Robert Stojnic and Roberta Raileanu and Rohan Maheswari and Rohit Girdhar and Rohit Patel and Romain Sauvestre and Ronnie Polidoro and Roshan Sumbaly and Ross Taylor and Ruan Silva and Rui Hou and Rui Wang and Saghar Hosseini and Sahana Chennabasappa and Sanjay Singh and Sean Bell and Seohyun Sonia Kim and Sergey Edunov and Shaoliang Nie and Sharan Narang and Sharath Raparthy and Sheng Shen and Shengye Wan and Shruti Bhosale and Shun Zhang and Simon Vandenhende and Soumya Batra and Spencer Whitman and Sten Sootla and Stephane Collot and Suchin Gururangan and Sydney Borodinsky and Tamar Herman and Tara Fowler and Tarek Sheasha and Thomas Georgiou and Thomas Scialom and Tobias Speckbacher and Todor Mihaylov and Tong Xiao and Ujjwal Karn and Vedanuj Goswami and Vibhor Gupta and Vignesh Ramanathan and Viktor Kerkez and Vincent Gonguet and Virginie Do and Vish Vogeti and Vítor Albiero and Vladan Petrovic and Weiwei Chu and Wenhan Xiong and Wenyin Fu and Whitney Meers and Xavier Martinet and Xiaodong Wang and Xiaofang Wang and Xiaoqing Ellen Tan and Xide Xia and Xinfeng Xie and Xuchao Jia and Xuewei Wang and Yaelle Goldschlag and Yashesh Gaur and Yasmine Babaei and Yi Wen and Yiwen Song and Yuchen Zhang and Yue Li and Yuning Mao and Zacharie Delpierre Coudert and Zheng Yan and Zhengxing Chen and Zoe Papakipos and Aaditya Singh and Aayushi Srivastava and Abha Jain and Adam Kelsey and Adam Shajnfeld and Adithya Gangidi and Adolfo Victoria and Ahuva Goldstand and Ajay Menon and Ajay Sharma and Alex Boesenberg and Alexei Baevski and Allie Feinstein and Amanda Kallet and Amit Sangani and Amos Teo and Anam Yunus and Andrei Lupu and Andres Alvarado and Andrew Caples and Andrew Gu and Andrew Ho and Andrew Poulton and Andrew Ryan and Ankit Ramchandani and Annie Dong and Annie Franco and Anuj Goyal and Aparajita Saraf and Arkabandhu Chowdhury and Ashley Gabriel and Ashwin Bharambe and Assaf Eisenman and Azadeh Yazdan and Beau James and Ben Maurer and Benjamin Leonhardi and Bernie Huang and Beth Loyd and Beto De Paola and Bhargavi Paranjape and Bing Liu and Bo Wu and Boyu Ni and Braden Hancock and Bram Wasti and Brandon Spence and Brani Stojkovic and Brian Gamido and Britt Montalvo and Carl Parker and Carly Burton and Catalina Mejia and Ce Liu and Changhan Wang and Changkyu Kim and Chao Zhou and Chester Hu and Ching-Hsiang Chu and Chris Cai and Chris Tindal and Christoph Feichtenhofer and Cynthia Gao and Damon Civin and Dana Beaty and Daniel Kreymer and Daniel Li and David Adkins and David Xu and Davide Testuggine and Delia David and Devi Parikh and Diana Liskovich and Didem Foss and Dingkang Wang and Duc Le and Dustin Holland and Edward Dowling and Eissa Jamil and Elaine Montgomery and Eleonora Presani and Emily Hahn and Emily Wood and Eric-Tuan Le and Erik Brinkman and Esteban Arcaute and Evan Dunbar and Evan Smothers and Fei Sun and Felix Kreuk and Feng Tian and Filippos Kokkinos and Firat Ozgenel and Francesco Caggioni and Frank Kanayet and Frank Seide and Gabriela Medina Florez and Gabriella Schwarz and Gada Badeer and Georgia Swee and Gil Halpern and Grant Herman and Grigory Sizov and Guangyi and Zhang and Guna Lakshminarayanan and Hakan Inan and Hamid Shojanazeri and Han Zou and Hannah Wang and Hanwen Zha and Haroun Habeeb and Harrison Rudolph and Helen Suk and Henry Aspegren and Hunter Goldman and Hongyuan Zhan and Ibrahim Damlaj and Igor Molybog and Igor Tufanov and Ilias Leontiadis and Irina-Elena Veliche and Itai Gat and Jake Weissman and James Geboski and James Kohli and Janice Lam and Japhet Asher and Jean-Baptiste Gaya and Jeff Marcus and Jeff Tang and Jennifer Chan and Jenny Zhen and Jeremy Reizenstein and Jeremy Teboul and Jessica Zhong and Jian Jin and Jingyi Yang and Joe Cummings and Jon Carvill and Jon Shepard and Jonathan McPhie and Jonathan Torres and Josh Ginsburg and Junjie Wang and Kai Wu and Kam Hou U and Karan Saxena and Kartikay Khandelwal and Katayoun Zand and Kathy Matosich and Kaushik Veeraraghavan and Kelly Michelena and Keqian Li and Kiran Jagadeesh and Kun Huang and Kunal Chawla and Kyle Huang and Lailin Chen and Lakshya Garg and Lavender A and Leandro Silva and Lee Bell and Lei Zhang and Liangpeng Guo and Licheng Yu and Liron Moshkovich and Luca Wehrstedt and Madian Khabsa and Manav Avalani and Manish Bhatt and Martynas Mankus and Matan Hasson and Matthew Lennie and Matthias Reso and Maxim Groshev and Maxim Naumov and Maya Lathi and Meghan Keneally and Miao Liu and Michael L. Seltzer and Michal Valko and Michelle Restrepo and Mihir Patel and Mik Vyatskov and Mikayel Samvelyan and Mike Clark and Mike Macey and Mike Wang and Miquel Jubert Hermoso and Mo Metanat and Mohammad Rastegari and Munish Bansal and Nandhini Santhanam and Natascha Parks and Natasha White and Navyata Bawa and Nayan Singhal and Nick Egebo and Nicolas Usunier and Nikhil Mehta and Nikolay Pavlovich Laptev and Ning Dong and Norman Cheng and Oleg Chernoguz and Olivia Hart and Omkar Salpekar and Ozlem Kalinli and Parkin Kent and Parth Parekh and Paul Saab and Pavan Balaji and Pedro Rittner and Philip Bontrager and Pierre Roux and Piotr Dollar and Polina Zvyagina and Prashant Ratanchandani and Pritish Yuvraj and Qian Liang and Rachad Alao and Rachel Rodriguez and Rafi Ayub and Raghotham Murthy and Raghu Nayani and Rahul Mitra and Rangaprabhu Parthasarathy and Raymond Li and Rebekkah Hogan and Robin Battey and Rocky Wang and Russ Howes and Ruty Rinott and Sachin Mehta and Sachin Siby and Sai Jayesh Bondu and Samyak Datta and Sara Chugh and Sara Hunt and Sargun Dhillon and Sasha Sidorov and Satadru Pan and Saurabh Mahajan and Saurabh Verma and Seiji Yamamoto and Sharadh Ramaswamy and Shaun Lindsay and Shaun Lindsay and Sheng Feng and Shenghao Lin and Shengxin Cindy Zha and Shishir Patil and Shiva Shankar and Shuqiang Zhang and Shuqiang Zhang and Sinong Wang and Sneha Agarwal and Soji Sajuyigbe and Soumith Chintala and Stephanie Max and Stephen Chen and Steve Kehoe and Steve Satterfield and Sudarshan Govindaprasad and Sumit Gupta and Summer Deng and Sungmin Cho and Sunny Virk and Suraj Subramanian and Sy Choudhury and Sydney Goldman and Tal Remez and Tamar Glaser and Tamara Best and Thilo Koehler and Thomas Robinson and Tianhe Li and Tianjun Zhang and Tim Matthews and Timothy Chou and Tzook Shaked and Varun Vontimitta and Victoria Ajayi and Victoria Montanez and Vijai Mohan and Vinay Satish Kumar and Vishal Mangla and Vlad Ionescu and Vlad Poenaru and Vlad Tiberiu Mihailescu and Vladimir Ivanov and Wei Li and Wenchen Wang and Wenwen Jiang and Wes Bouaziz and Will Constable and Xiaocheng Tang and Xiaojian Wu and Xiaolan Wang and Xilun Wu and Xinbo Gao and Yaniv Kleinman and Yanjun Chen and Ye Hu and Ye Jia and Ye Qi and Yenda Li and Yilin Zhang and Ying Zhang and Yossi Adi and Youngjin Nam and Yu and Wang and Yu Zhao and Yuchen Hao and Yundi Qian and Yunlu Li and Yuzi He and Zach Rait and Zachary DeVito and Zef Rosnbrick and Zhaoduo Wen and Zhenyu Yang and Zhiwei Zhao and Zhiyu Ma},
      year={2024},
      eprint={2407.21783},
      archivePrefix={arXiv},
      primaryClass={cs.AI},
      url={https://arxiv.org/abs/2407.21783}, 
}

\appendix
\raggedbottom
\renewcommand{\topfraction}{0.9}\renewcommand{\dbltopfraction}{0.9}\renewcommand{\textfraction}{0.05}
\renewcommand{\floatpagefraction}{0.6}\renewcommand{\dblfloatpagefraction}{0.6}
\setcounter{topnumber}{4}\setcounter{dbltopnumber}{3}\setcounter{totalnumber}{6}

\newcommand{\addedcolorname}{black}
\newcommand{\addedcolor}{\color{\addedcolorname}}

\section{Implementation Details}
\label{app:hparams}

\paragraph{Models.}
Table~\ref{tab:licenses} gives the Hugging Face identifiers of the five backbones and the four public checkpoints.

\paragraph{Training of the latent-CoT models.}
We trained 16 of the 20 models on RTX 4090 GPUs (Table~\ref{tab:recipes}).
All models of a backbone start from the same checkpoint, obtained by fine-tuning the backbone on the written solutions of GSM8K-Aug (the CoT stage).
This stage takes 2 epochs for Qwen3.5-0.8B, Gemma-4-E2B and Ministral-3-3B, 3 epochs for Llama-3.2-1B and 25 epochs for GPT-2 (35.7 GPU-hours in total).
GPT-2 is fully fine-tuned, as in the Coconut code.
The other backbones are trained with LoRA (rank 128, $\alpha = 32$), the setting that CODI and SIM-CoT use for Llama models.
The gate is trained afterwards on the frozen model, so this choice affects only the backbone and not \method{}.
Our ReMi re-implementation uses the same settings.
Coconut and SIM-CoT (Coconut) add one latent step per curriculum stage and train for the remaining epochs with all $K$ steps.
A stage lasts one epoch, or three epochs for GPT-2.
CODI and SIM-CoT (CODI) use a distillation weight of 20, a cosine schedule with 3\% warm-up, gradient clipping at 2 and weight decay 0.1.
The other models use weight decay 0.01.
SIM-CoT uses a step-level loss weight of 1.
GPT-2 uses two continuous thoughts per step, and the other backbones use one.
For Qwen3.5-0.8B, Gemma-4-E2B and Ministral-3-3B, each epoch uses a different random subset of 128k training questions.
The GPT-2 models are trained with $K = 6$ until epoch 35.
We keep the checkpoint with the highest validation accuracy.
Training the 16 models took about 1,800 GPU-hours.

\begin{table}[t]
  \centering
  \small
  \setlength{\tabcolsep}{3pt}
  \resizebox{\columnwidth}{!}{%
  \begin{tabular}{llcccc}
    \toprule
    Backbone & Method & LR & Batch & Epochs & Ckpt \\
    \midrule
    Qwen3.5-0.8B & Coconut           & 3e-4 & 128 & 11 & 11 \\
                 & SIM-CoT (Coconut) & 3e-4 & 128 & 11 & 11 \\
                 & CODI              & 8e-4 & 128 & 11 & 11 \\
                 & SIM-CoT (CODI)    & 8e-4 & 128 & 11 & 11 \\
    \midrule
    Gemma-4-E2B  & Coconut           & 3e-4 & 128 & 11 & 11 \\
                 & SIM-CoT (Coconut) & 3e-4 & 128 & 11 & 11 \\
                 & CODI              & 8e-4 & 128 & 11 & 10 \\
                 & SIM-CoT (CODI)    & 8e-4 & 128 & 11 & 11 \\
    \midrule
    Ministral-3-3B & Coconut           & 3e-4 & 128 & 11 & 10 \\
                   & SIM-CoT (Coconut) & 3e-4 & 128 & 11 & 11 \\
                   & CODI              & 3e-4 & 128 & 11 & 11 \\
                   & SIM-CoT (CODI)    & 3e-4 & 128 & 11 & 11 \\
    \midrule
    GPT-2        & Coconut           & 1e-4 & 128 / 32 & 35 & 28 \\
                 & SIM-CoT (Coconut) & 1e-4 & 128 & 35 & 34 \\
    \midrule
    Llama-3.2-1B & Coconut           & 3e-4 & 64 & 9 & 9 \\
                 & SIM-CoT (Coconut) & 3e-4 & 32 & 9 & 8 \\
    \bottomrule
  \end{tabular}}
  \caption{Training settings of the 16 latent-CoT models we trained. LR: learning rate. Batch: effective batch size (GPT-2 Coconut: 128 for the first 20 epochs, then 32). Ckpt: epoch of the checkpoint we use, chosen by validation accuracy.}
  \label{tab:recipes}
\end{table}

\begin{table*}[t]
  \centering
  \footnotesize
  \setlength{\tabcolsep}{4pt}
  \resizebox{\textwidth}{!}{%
  \begin{tabular}{lllcccccc}
    \toprule
    Backbone & Method & & GSM8K & GSM-Hard & SVAMP & MultiArith & Avg & Latency (ms) \\
    \midrule
    Qwen3.5-0.8B & Coconut & Full & 33.21 & 7.96 & 46.60 & 72.78 & 40.14 & 374.1 \\
     & & \method{} & 33.06 (5.60) & 8.26 (5.71) & 46.50 (3.75) & 69.44 (4.10) & 39.32 (4.79) & 295.2 \\
     & SIM-CoT (Coconut) & Full & 36.32 & 9.48 & 47.10 & 88.33 & 45.31 & 370.6 \\
     & & \method{} & 36.01 (5.91) & 9.17 (6.25) & 47.10 (4.22) & 87.78 (3.78) & 45.02 (5.04) & 298.3 \\
     & CODI & Full & 37.15 & 9.33 & 54.70 & 76.67 & 44.46 & 383.3 \\
     & & \method{} & 37.00 (4.98) & 9.48 (4.95) & 54.70 (2.91) & 76.67 (3.47) & 44.46 (4.08) & 284.5 \\
     & SIM-CoT (CODI) & Full & 37.76 & 7.96 & 49.10 & 78.89 & 43.43 & 383.1 \\
     & & \method{} & 37.76 (8.00) & 7.96 (8.00) & 49.20 (7.99) & 78.89 (8.00) & 43.45 (8.00) & 383.6 \\
    \midrule
    Gemma-4-E2B & Coconut & Full & 37.45 & 11.07 & 60.70 & 80.56 & 47.44 & 489.1 \\
     & & \method{} & 36.54 (2.52) & 10.46 (2.54) & 59.90 (1.90) & 80.56 (1.82) & 46.87 (2.19) & 300.6 \\
     & SIM-CoT (Coconut) & Full & 41.47 & 11.68 & 56.70 & 88.89 & 49.68 & 498.5 \\
     & & \method{} & 40.64 (5.78) & 11.45 (5.78) & 57.40 (4.28) & 86.11 (4.03) & 48.90 (4.97) & 395.2 \\
     & CODI & Full & 52.92 & 13.04 & 58.80 & 97.22 & 55.50 & 497.4 \\
     & & \method{} & 51.55 (7.11) & 12.51 (7.14) & 58.90 (4.01) & 96.67 (6.23) & 54.91 (6.12) & 434.9 \\
     & SIM-CoT (CODI) & Full & 56.48 & 14.40 & 64.30 & 98.33 & 58.38 & 510.4 \\
     & & \method{} & 56.48 (7.99) & 14.40 (8.00) & 64.30 (8.00) & 98.33 (8.00) & 58.38 (8.00) & 510.6 \\
    \midrule
    Ministral-3-3B & Coconut & Full & 32.98 & 7.73 & 40.60 & 75.56 & 39.22 & 304.7 \\
     & & \method{} & 32.45 (3.76) & 7.20 (3.47) & 40.70 (2.55) & 70.00 (2.94) & 37.59 (3.18) & 207.6 \\
     & SIM-CoT (Coconut) & Full & 37.53 & 9.40 & 47.40 & 81.11 & 43.86 & 305.8 \\
     & & \method{} & 36.92 (5.51) & 9.55 (6.44) & 48.30 (3.64) & 78.33 (3.64) & 43.28 (4.81) & 240.5 \\
     & CODI & Full & 56.10 & 16.07 & 70.10 & 95.00 & 59.32 & 312.3 \\
     & & \method{} & 54.06 (6.84) & 16.07 (6.92) & 70.50 (4.08) & 95.00 (5.72) & 58.91 (5.89) & 267.1 \\
     & SIM-CoT (CODI) & Full & 52.77 & 15.31 & 68.40 & 95.56 & 58.01 & 310.9 \\
     & & \method{} & 52.77 (8.00) & 15.31 (8.00) & 68.40 (8.00) & 95.56 (8.00) & 58.01 (8.00) & 311.4 \\
    \midrule
    GPT-2 & Coconut & Full & 24.26 & 4.62 & 29.30 & 45.00 & 25.80 & 39.2 \\
     & & \method{} & 23.81 (5.19) & 4.47 (5.16) & 29.50 (3.77) & 45.56 (4.07) & 25.83 (4.55) & 32.3 \\
     & SIM-CoT (Coconut) & Full & 37.23 & 8.19 & 39.10 & 84.44 & 42.24 & 38.6 \\
     & & \method{} & 37.30 (4.77) & 8.42 (4.89) & 39.20 (3.33) & 84.44 (3.57) & 42.34 (4.14) & 30.1 \\
     & CODI\pub & Full & 43.06 & 9.70 & 42.10 & 92.78 & 46.91 & 63.1 \\
     & & \method{} & 42.84 (5.58) & 9.63 (5.70) & 42.50 (4.13) & 91.11 (4.75) & 46.52 (5.04) & 57.5 \\
     & SIM-CoT (CODI)\pub & Full & 42.23 & 9.63 & 42.60 & 93.89 & 47.09 & 62.5 \\
     & & \method{} & 41.55 (5.31) & 9.55 (5.38) & 43.40 (4.00) & 90.56 (4.43) & 46.26 (4.78) & 57.0 \\
    \midrule
    Llama-3.2-1B & Coconut & Full & 36.39 & 8.57 & 49.50 & 91.11 & 46.39 & 132.0 \\
     & & \method{} & 36.24 (5.40) & 8.49 (5.26) & 50.60 (3.77) & 90.00 (4.76) & 46.33 (4.80) & 118.0 \\
     & SIM-CoT (Coconut) & Full & 38.97 & 8.87 & 50.00 & 87.78 & 46.40 & 132.5 \\
     & & \method{} & 38.97 (4.20) & 8.95 (3.94) & 50.20 (2.62) & 90.00 (3.09) & 47.03 (3.46) & 103.6 \\
     & CODI\pub & Full & 55.27 & 12.81 & 61.30 & 97.22 & 56.65 & 149.3 \\
     & & \method{} & 55.04 (5.35) & 12.66 (5.55) & 61.50 (3.65) & 97.22 (3.95) & 56.61 (4.63) & 137.4 \\
     & SIM-CoT (CODI)\pub & Full & 55.80 & 12.59 & 61.10 & 97.22 & 56.68 & 148.5 \\
     & & \method{} & 55.57 (4.50) & 12.74 (4.68) & 61.20 (2.83) & 97.22 (3.15) & 56.68 (3.79) & 128.1 \\
    \midrule
    \multicolumn{2}{l}{Average (20 models)} & Full & 42.27 & 10.42 & 51.98 & 85.92 & 47.64 (7.20) & 275.3 \\
     & & \method{} & 41.83 & 10.34 & 52.20 & 84.97 & 47.33 (5.01) & 229.7 \\
    \bottomrule
  \end{tabular}}
  \caption{Per-set accuracy (\%) of all 20 models; mean latent steps of \method{} in parentheses (full $K$ uses $K = 8$ for the first three backbones and $K = 6$ for GPT-2 and Llama-3.2-1B). Latency is measured end to end (Section~\ref{sec:setup}). \pub: public checkpoint.}
  \label{tab:full}
\end{table*}

\paragraph{Gate.}
Inputs are the latent thoughts $z_k$ of all $K$ steps of 20k training questions (GSM8K-Aug, sampled with a fixed seed), standardized per dimension.
We fit the logistic regression with binary cross-entropy (positive weight $\#\text{neg}/\#\text{pos}$) using Adam (learning rate 0.05, weight decay $10^{-4}$) for 300 full-batch epochs.
GPT-2 Coconut and SIM-CoT (Coconut) use two continuous thoughts per step, as in Coconut; for these models, $z_k$ is the concatenation of the two.
At inference, one gate evaluation costs $2(d{+}1)$ FLOPs and at most 0.035 ms.

\begin{table}[t]
  \centering
  \addedcolor
  \captionsetup{font+={color=\addedcolorname}}
  \small
  \setlength{\tabcolsep}{3pt}
  \resizebox{\columnwidth}{!}{%
  \begin{tabular}{lccccc}
    \toprule
    \method{} vs. & GSM8K & GSM-Hard & SVAMP & MultiArith & Avg \\
    \midrule
    LWTS-RL & $+0.84$ & $+0.23$ & $+0.90$ & $+5.56$\rlap{$^{*}$} & $+1.88$ {\scriptsize[$+0.76$, $+3.10$]} \\
    ReMi, Llama-3.2-1B & $+7.66$\rlap{$^{*}$} & $+1.98$\rlap{$^{*}$} & $+4.50$\rlap{$^{*}$} & $+11.67$\rlap{$^{*}$} & $+6.45$ {\scriptsize[$+4.62$, $+8.38$]} \\
    ReMi, GPT-2 ($K = 5$) & $+3.64$\rlap{$^{*}$} & $+1.21$ & $+3.00$\rlap{$^{*}$} & $+4.45$ & $+3.07$ {\scriptsize[$+1.54$, $+4.65$]} \\
    \bottomrule
  \end{tabular}}
  \caption{Accuracy of \method{} minus that of LWTS-RL and ReMi on the same questions (points). Against LWTS-RL, \method{} is attached to LWTS-SFT. $^{*}$: significant (exact McNemar test, Holm correction over the four sets, $\alpha = 0.05$). Avg: mean over the four sets with a 95\% paired-bootstrap interval.}
  \label{tab:stats_baselines}
\end{table}

\begin{table}[t]
  \centering
  \addedcolor
  \captionsetup{font+={color=\addedcolorname}}
  \small
  \setlength{\tabcolsep}{3pt}
  \resizebox{\columnwidth}{!}{%
  \begin{tabular}{lccc}
    \toprule
    Rule \& model & Acc & Steps & $\Delta$ vs.\ base \\
    \midrule
    \multicolumn{4}{l}{\emph{LWTS, Llama-3.2-1B (base: LWTS-SFT)}} \\
    Base model, full $K$ & 54.00 & 6.00 & -- \\
    LWTS-RL, full $K$ & 35.87 & 6.00 & $-18.13$ \\
    LWTS-RL, its own stop decision & 52.26 & 1.46 & $-1.74$ \\
    \method{}, $\tau = 0.5$ & 54.00 & 3.61 & $0.00$ \\
    \method{}, rule of Section~\ref{sec:method} & 54.14 & 4.89 & $+0.14$ \\
    \midrule
    \multicolumn{4}{l}{\emph{ReMi, Llama-3.2-1B (base: SIM-CoT)}} \\
    Base model, full $K$ & 46.40 & 6.00 & -- \\
    ReMi, full $K$ & 23.72 & 6.00 & $-22.68$ \\
    ReMi, its own rule ($\tau = 0.5$) & 40.58 & 2.50 & $-5.82$ \\
    ReMi head, rule of Section~\ref{sec:method} & 40.81 & 2.19 & $-5.60$ \\
    \method{}, $\tau = 0.5$ & 47.00 & 3.49 & $+0.60$ \\
    \method{}, rule of Section~\ref{sec:method} & 47.03 & 3.46 & $+0.62$ \\
    \midrule
    \multicolumn{4}{l}{\emph{ReMi, GPT-2, $K = 5$ (base: SIM-CoT)}} \\
    Base model, full $K$ & 42.84 & 5.00 & -- \\
    ReMi, full $K$ & 14.51 & 5.00 & $-28.33$ \\
    ReMi, its own rule ($\tau = 0.5$) & 39.70 & 2.53 & $-3.14$ \\
    ReMi head, rule of Section~\ref{sec:method} & 39.79 & 2.53 & $-3.04$ \\
    \method{}, $\tau = 0.5$ & 42.75 & 3.46 & $-0.09$ \\
    \method{}, rule of Section~\ref{sec:method} & 42.77 & 3.98 & $-0.06$ \\
    \bottomrule
  \end{tabular}}
  \caption{Decomposing the accuracy loss of LWTS and ReMi (four main test sets). Acc: accuracy (\%). Steps: mean latent steps. $\Delta$ vs.\ base: accuracy change relative to the base model at full $K$ (points). The stop probabilities of LWTS-RL are not stored, so its head is evaluated only with its own decision.}
  \label{tab:stats_decomp}
\end{table}

\begin{table}[t]
  \centering
  \addedcolor
  \captionsetup{font+={color=\addedcolorname}}
  \small
  \setlength{\tabcolsep}{3pt}
  \resizebox{\columnwidth}{!}{%
  \begin{tabular}{lccccc}
    \toprule
     & \multicolumn{2}{c}{Main test sets} & \multicolumn{2}{c}{Held-out test sets} & \\
    \cmidrule(lr){2-3} \cmidrule(lr){4-5}
    Stopping rule & $\Delta$Acc & Saved & $\Delta$Acc & Saved & Latency \\
    \midrule
    \multicolumn{6}{l}{\emph{Stopping signal}} \\
    \method{} & $-0.31$ & 30\% & $+0.23$ & 47\% & 0.81 \\
    Answer stability (trial answers) & $-0.12$ & 21\% & $+0.20$ & 26\% & 1.91 \\
    Answer confidence (trial answers, DEER-style) & $-0.14$ & 19\% & $+0.02$ & 31\% & 3.01 \\
    Latent convergence (AdaAnchor-style) & $-0.10$ & 21\% & $+0.18$ & 32\% & 0.87 \\
    \midrule
    \multicolumn{6}{l}{\emph{Gate label (gates trained on 5k questions)}} \\
    $\mathbf{1}[k > N]$ (\method{}) & $-0.36$ & 31\% & $+0.14$ & 40\% & -- \\
    $\mathbf{1}[\hat{a}_k = \hat{a}_K]$ & $-0.18$ & 23\% & $+0.10$ & 43\% & -- \\
    \bottomrule
  \end{tabular}}
  \caption{Other stopping signals and gate labels on the 20 models. $\Delta$Acc: accuracy change relative to full $K$ (points). Saved: share of latent steps removed. Held-out test sets: ASDiv, AddSub and SingleEq, which were not used for any design choice. Latency (all seven test sets): time relative to full $K$, obtained from the measured time of a latent step and of decoding an answer. All settings are chosen on the validation set with the rule of Section~\ref{sec:method}.}
  \label{tab:alt}
\end{table}

\paragraph{Latency.}
We measure latency end to end on one RTX 4090 with batch size 1 and KV caching, with the gate evaluated inside the decoding loop after each latent step.
The measured time includes encoding the question, the latent steps, the gate evaluations and decoding the answer; full $K$ is measured in the same way.
We measure the first 200 questions of each main test set (all 180 of MultiArith); after 10 warm-up questions, each question is timed twice and we keep the minimum.
Four models are measured at a time, one per GPU, each with its own CPU cores; measured alone, two of them show the same reduction and up to 3\% shorter times.
GPT-2 Coconut and SIM-CoT (Coconut) run in float32 and the other models in bfloat16, with PyTorch and Hugging Face Transformers and without CUDA graphs.

\begingroup\addedcolor
\paragraph{Statistical analyses.}
The analyses in Appendices~\ref{app:remi}, \ref{app:alt}, \ref{app:tau}, \ref{app:stats} and~\ref{app:gate} use only the evaluation results behind Tables~\ref{tab:main} and~\ref{tab:lwts}.
For every test question, these results record whether the answer after each latent step is correct, together with the latent thoughts and the gate's stop probabilities, so no model or gate is retrained.
Intervals are 95\% percentile intervals from 10,000 bootstrap resamples unless stated otherwise.
\par\endgroup

\begin{table}[t]
  \centering
  \small
  \setlength{\tabcolsep}{3pt}
  \resizebox{\columnwidth}{!}{%
  \begin{tabular}{lccc}
    \toprule
    Rule for $\tau$ & Acc & Saved & $\Delta$ vs.\ \method{} \\
    \midrule
    \method{} (accuracy constraint, $\delta{=}1$) & 47.33 & 30\% & -- \\
    Best on $\mathcal{T}$, no constraint & 46.65 & 33\% & $-0.69$ {\scriptsize[$-0.80$, $-0.57$]} \\
    Best on $\mathcal{T}^{+}$, always & 47.40 & 22\% & $+0.06$ {\scriptsize[$-0.01$, $+0.14$]} \\
    Youden's $J$ on step labels & 42.94 & 51\% & $-4.39$ {\scriptsize[$-4.63$, $-4.16$]} \\
    Fixed $\tau = 0.5$ & 43.26 & 50\% & $-4.07$ {\scriptsize[$-4.29$, $-3.85$]} \\
    \bottomrule
  \end{tabular}}
  \caption{Rules for choosing $\tau$ (20 models, four main test sets). $\Delta$: accuracy difference from \method{}, with a 95\% paired-bootstrap confidence interval over test questions. Full $K$: 47.64\% / 7.20 steps.}
  \label{tab:tau}
\end{table}

\begin{table}[t]
  \centering
  \addedcolor
  \captionsetup{font+={color=\addedcolorname}}
  \small
  \setlength{\tabcolsep}{3pt}
  \resizebox{\columnwidth}{!}{%
  \begin{tabular}{lcccc}
    \toprule
    Rule for $\tau$ & $\Delta$Acc & Saved & Drop $>1$ & Worst \\
    \midrule
    \method{} (accuracy constraint) & $-0.33$ {\scriptsize[$-0.47$, $-0.22$]} & 29\% {\scriptsize[26, 33]} & 7.4\% & $-1.63$ \\
    Best on $\mathcal{T}$, no constraint & $-1.03$ {\scriptsize[$-1.39$, $-0.93$]} & 33\% {\scriptsize[30, 36]} & 17.6\% & $-9.04$ \\
    \bottomrule
  \end{tabular}}
  \caption{Sensitivity of the $\tau$ choice to the 500 validation questions. The validation set is resampled 2,000 times, the rule is rerun on each resample, and the chosen $\tau$ is applied to the four main test sets. $\Delta$Acc and Saved: 20-model averages, median with 5th and 95th percentiles. Drop $>1$: share of (model, resample) pairs that lose more than one point. Worst: median of the largest single-model drop.}
  \label{tab:stats_tau}
\end{table}

\begin{table}[t]
  \centering
  \addedcolor
  \captionsetup{font+={color=\addedcolorname}}
  \small
  \setlength{\tabcolsep}{3pt}
  \resizebox{\columnwidth}{!}{%
  \begin{tabular}{lccc}
    \toprule
    Rule for $\tau$ & $\Delta$Acc & Worst & Saved \\
    \midrule
    \method{} (accuracy constraint, $\delta{=}1$) & $+0.23$ & $-0.52$ & 47\% \\
    Best on $\mathcal{T}$, no constraint & $+0.11$ & $-1.52$ & 53\% \\
    Best on $\mathcal{T}^{+}$, always & $+0.23$ & $-0.28$ & 33\% \\
    Youden's $J$ on step labels & $-0.57$ & $-6.85$ & 66\% \\
    Fixed $\tau = 0.5$ & $-0.55$ & $-6.91$ & 65\% \\
    \bottomrule
  \end{tabular}}
  \caption{The rules of Table~\ref{tab:tau} on ASDiv, AddSub and SingleEq, which were not used for any design choice. $\Delta$Acc: accuracy change relative to full $K$ (points), averaged over the 20 models and three test sets. Worst: largest drop of a single model. Saved: share of latent steps removed.}
  \label{tab:stats_heldout}
\end{table}

\section{Comparison with LWTS and ReMi}
\label{app:remi}

ReMi trains an exit head jointly with the backbone and stops when the head's probability exceeds 0.5.
No code is available, so we re-implemented it from its paper, starting from SIM-CoT (Coconut) models; for GPT-2 we trained SIM-CoT with ReMi's recipe ($K = 5$), so the GPT-2 full-$K$ numbers differ from those in Table~\ref{tab:main}.
Table~\ref{tab:lwts} shows that \method{} keeps full-$K$ accuracy, whereas ReMi loses 3 to 6 points.

\begingroup\addedcolor
\method{} is more accurate than LWTS-RL and ReMi on every main test set (Table~\ref{tab:stats_baselines}).
On the same questions, it is more accurate in all 12 pairs of baseline and test set, and the difference is significant in 7 of them.
The gap comes from the retrained models, not from their threshold rule (Table~\ref{tab:stats_decomp}).
With the rule of Section~\ref{sec:method}, ReMi's exit head still loses 5.60 and 3.04 points, and with ReMi's fixed $\tau = 0.5$, \method{} still keeps full-$K$ accuracy.
Run for all $K$ steps, the retrained models lose 18 to 28 points, so they no longer work without their stopping rule, whereas \method{} leaves the base model unchanged.

The same-step comparison in Figure~\ref{fig:matched} and Section~\ref{sec:results} matches the mean number of latent steps on the four main test sets.
\method{} lowers $\tau$, ReMi adjusts its exit threshold, and LWTS-RL runs a fixed number of steps because its stop probabilities are not available; accuracy at a non-integer number of steps is interpolated between the two neighboring settings.
With 95\% paired-bootstrap intervals over questions, LWTS-RL, ReMi on Llama-3.2-1B and ReMi on GPT-2 run with \method{}'s steps are 15.5 [13.5, 17.5], 10.3 [8.3, 12.2] and 14.2 [12.1, 16.3] points less accurate than \method{}.
Run with each baseline's steps, \method{} differs from them by $+0.8$ [$-0.3$, $+2.1$], $+5.0$ [$+3.0$, $+6.9$] and $-0.6$ [$-2.3$, $+1.1$] points.
\par\endgroup

\begingroup\addedcolor
\section{Other Stopping Signals and Labels}
\label{app:alt}

\paragraph{Stopping signals.}
On the main test sets, all rules stay within 0.31 points of full $K$; on the held-out test sets, none is significantly more accurate than \method{}. On both, \method{} removes the most latent steps, and it is the fastest of the rules (Table~\ref{tab:alt}).
All rules read the same frozen models, and their settings are chosen on the validation set with the rule of Section~\ref{sec:method}.

Rules that check the model's answer decode a trial answer after every latent step and stop once it no longer changes (answer stability) or once its mean token probability exceeds a threshold, as DEER does for explicit CoT \citep{yang2025dynamicearlyexitreasoning}.
A trial answer takes 137 ms on average, about as long as seven latent steps, so these rules cost more time than they save.
Answer stability keeps all $K$ steps on 7 of the 20 models and is slower than full $K$ on the other 13; answer confidence is slower than full $K$ on all 20 models.

A rule that stops once consecutive latent thoughts have a cosine similarity above a threshold for two steps, following the halting criterion of AdaAnchor \citep{sheshanarayana2026thinkinglatentsadaptiveanchor}, needs no trial answer but removes 21\% and 32\% of the steps on the main and held-out test sets, against 30\% and 47\% for \method{}.
Convergence of the latent thoughts is a weak sign that the answer is ready: at the same step $k \geq 3$ on GSM8K, it separates questions whose answer no longer changes from the others with an AUC of 0.53, against 0.67 for the gate.
On the four public CODI and SIM-CoT (CODI) checkpoints, the rule removes only 7\% of the steps, against 24\% for \method{}; on GPT-2 CODI, for example, consecutive latent thoughts have a mean cosine similarity of 0.23 but thoughts two steps apart 0.84, so they alternate rather than converge.

\paragraph{Gate label.}
The gate can also be trained with a label built from the model's own answers, $\mathbf{1}[\hat{a}_k = \hat{a}_K]$, which is 1 when the answer after step $k$ already equals the full-$K$ answer; this label requires running the model on the training questions. With gates trained on 5k questions, it removes fewer steps than the label of Eq.~\eqref{eq:label} on the main test sets (23\% against 31\%) and about as many on the held-out test sets (43\% against 40\%).
On the three SIM-CoT (CODI) models we trained, where \method{} keeps all steps, this label removes 3\% to 16\% of the steps at a cost of 0.06 to 0.30 points.
\par\endgroup

\begin{table}[t]
  \centering
  \small
  \setlength{\tabcolsep}{3pt}
  \resizebox{\columnwidth}{!}{%
  \begin{tabular}{lccc}
    \toprule
    Stopping rule & Acc & Saved & $\Delta$ vs.\ \method{} \\
    \midrule
    \method{} & 54.75 & 37\% & -- \\
    Fixed $k$, best on validation & 54.83 & 19\% & $+0.08$ {\scriptsize[$-0.01$, $+0.18$]} \\
    Fixed $k$, same mean steps as \method{} & 54.36 & 37\% & $-0.39$ {\scriptsize[$-0.46$, $-0.32$]} \\
    \bottomrule
  \end{tabular}}
  \caption{\method{} vs.\ fixed step counts (20 models, seven test sets). $\Delta$: accuracy difference from \method{}, with a 95\% paired-bootstrap confidence interval over test questions. Full $K$: 54.82\% / 7.20 steps.}
  \label{tab:fixedk}
\end{table}

\section{Threshold Rules}
\label{app:tau}

Among the rules we compared for choosing $\tau$, only the accuracy constraint of Section~\ref{sec:method} both keeps accuracy close to full $K$ and removes many steps (Table~\ref{tab:tau}).
All of these rules use only the validation set.
Without the constraint, the best $\tau$ on $\mathcal{T}$ loses 0.69 points more than \method{}.
Selecting on the extended grid $\mathcal{T}^{+}$ for every model is about as accurate as \method{} but saves only 22\% of the steps.
Youden's $J$ on the step labels and a fixed $\tau = 0.5$ stop too early.
The tolerance $\delta$ of the constraint barely matters: with $\delta = 0.5$, 1 and 2, \method{} loses 0.29, 0.31 and 0.36 points relative to full $K$, respectively.

\begingroup\addedcolor
The choice of $\tau$ does not depend on which questions form the validation set (Table~\ref{tab:stats_tau}).
We resample the 500 validation questions 2,000 times, rerun the rule on each resample and apply the chosen $\tau$ to the four main test sets.
The 20-model averages vary little, and the accuracy constraint more than halves the share of model-level drops larger than one point (7.4\% against 17.6\% without it).
The rule also holds on test sets that no design choice used (Table~\ref{tab:stats_heldout}).
On ASDiv, AddSub and SingleEq, the rules rank as on the main test sets, and the accuracy constraint keeps every model within 0.52 points of full $K$ while removing 47\% of the latent steps.
\par\endgroup

\begin{table}[t]
  \centering
  \small
  \setlength{\tabcolsep}{3pt}
  \resizebox{\columnwidth}{!}{%
  \begin{tabular}{lrccccc}
    \toprule
    & & & \multicolumn{2}{c}{\method{}} & \multicolumn{2}{c}{Fixed $k$} \\
    \cmidrule(lr){4-5} \cmidrule(lr){6-7}
    Test set & $n$ & Full $K$ & Acc & Saved & Acc & Saved \\
    \midrule
    MultiArith, all & 580 & 85.06 & 84.22 & 36\% & 84.73 & 19\% \\
    ASDiv, dedup. & 2,139 & 63.29 & 63.24 & 44\% & 63.38 & 19\% \\
    SingleEq, dedup. & 324 & 68.97 & 68.98 & 46\% & 69.07 & 19\% \\
    \bottomrule
  \end{tabular}}
  \caption{Sensitivity of Table~\ref{tab:generalization} to the MultiArith split and to near-duplicate removal (20-model averages).}
  \label{tab:dedup}
\end{table}

\section{Fixed $k$ at the Same Budget}
\label{app:fixedk}

On average over the seven test sets, a fixed number of steps either removes fewer steps than \method{} or is less accurate (Table~\ref{tab:fixedk}).
A fixed $k$ chosen on validation data is about as accurate as \method{} but saves only half as many steps.
A single fixed $k$ that matches \method{}'s mean step count is 0.39 points less accurate than \method{}, and five models then lose more than one point relative to full $K$.
Non-integer step counts are obtained by interpolating the accuracies of the two neighboring $k$.

\begin{table}[t]
  \centering
  \addedcolor
  \captionsetup{font+={color=\addedcolorname}}
  \small
  \setlength{\tabcolsep}{3pt}
  \resizebox{\columnwidth}{!}{%
  \begin{tabular}{lccc}
    \toprule
    Quantity (20-model average) & Value & Questions & Models and questions \\
    \midrule
    Accuracy change, mean over test sets & $-0.31$ & [$-0.45$, $-0.17$] & [$-0.62$, $-0.04$] \\
    Accuracy change, all questions pooled & $-0.17$ & [$-0.26$, $-0.08$] & [$-0.35$, $-0.01$] \\
    Latent steps saved & 30.0\% & [29.7, 30.3] & [22.0, 38.1] \\
    End-to-end latency saved & 15.9\% & [15.5, 16.2] & [11.5, 20.2] \\
    \bottomrule
  \end{tabular}}
  \caption{Uncertainty of the averages in Table~\ref{tab:main}, four main test sets. Questions: 95\% bootstrap interval that resamples test questions only. Models and questions: two-level bootstrap that also resamples the 20 models. Accuracy changes are in points relative to full $K$.}
  \label{tab:stats_headline}
\end{table}

\section{Sensitivity of the Additional Test Sets}
\label{app:dedup}

Overlap between the test sets does not explain the results of Table~\ref{tab:generalization}: they hold when we change the test sets in two ways (Table~\ref{tab:dedup}).
First, MultiArith uses all 580 unique questions (training and test splits combined).
Second, ASDiv and SingleEq questions that nearly duplicate a question from GSM8K (train, validation or test) or from a test set listed before them are removed; a question counts as a near-duplicate if at least 80\% of its word 8-grams appear in a single earlier question (rule chosen before results were viewed).
This removes 20 ASDiv and 184 SingleEq questions (119 shared with AddSub, 65 with ASDiv); AddSub is unchanged.

\begingroup\addedcolor
\section{Uncertainty Across Models}
\label{app:stats}

The savings in Table~\ref{tab:main} are not specific to the 20 models we evaluated (Table~\ref{tab:stats_headline}).
Each model was trained once, so a different set of models of the same kinds could give different averages.
A two-level bootstrap estimates this variation: it draws 20 models with replacement and, within each test set, draws the questions shared by all drawn models.
The latent steps saved then stay between 22.0\% and 38.1\%, the end-to-end latency saved between 11.5\% and 20.2\%, and the accuracy change between $-0.62$ and $-0.04$ points.

No single backbone or method drives these averages.
Removing all models of one backbone, or of one method, gives an accuracy change between $-0.42$ and $-0.21$ points and a step saving between 26\% and 36\%.
The savings are not limited to the models we trained.
The four public checkpoints, trained by their original authors, lose the same 0.31 points as our 16 models and save 24\% of the steps, against 32\% for ours.
Models with lower full-$K$ accuracy do not save significantly more steps (Spearman $-0.36$, permutation $p = 0.12$).

Weighting every question equally gives a smaller accuracy drop, 0.17 points instead of 0.31.
Table~\ref{tab:main} weights the four test sets equally, so the 180 MultiArith questions count as much as the 1,319 GSM8K questions.

\section{Additional Analyses of the Gate}
\label{app:gate}

\paragraph{The gate stops early on the right questions.}
When the full-$K$ answer is correct, an early stop by the gate changes it in only 3.77\% of cases (Section~\ref{sec:analysis}), and this low rate is not due to chance.
We reassign the gate's stopping steps at random among the questions of each model and test set 10,000 times, which keeps the number of steps saved the same.
The rate then rises to 6.20\% on average (95\% of the reassignments between 5.77\% and 6.65\%), and no reassignment is as low as the gate's ($p < 10^{-4}$).
Nor is the low rate explained by solution length.
On GSM8K, reassigning the stopping steps only among questions whose reference solutions have the same number of steps $N$ still gives 5.99\% [5.53, 6.46], against 4.58\% for the gate ($p < 10^{-4}$).

\paragraph{The gate reads the progress of the solution, not the step index.}
A gate that had only learned to stop after a certain number of steps would give every question the same output at a given step $k$.
Instead, at each step $k$ on GSM8K, $p_k$ is higher for questions whose reference solution has already ended ($N < k$) than for the others.
Measured by the AUC between the two groups and pooled over $k$, this separation is 0.85 on average and lies between 0.68 and 0.91 for each of the 20 models.
It is 0.87 to 0.89 even on the three SIM-CoT (CODI) models we trained, on which \method{} does not stop early; on these models, the gate finds the end of the solution, but the answer is not yet ready (Section~\ref{sec:analysis}).

\paragraph{Models that saturate early save more steps.}
Both the early saturation of Section~\ref{sec:background} and its link to the savings in Figure~\ref{fig:sat_vs_saving} hold beyond these 20 models.
The mean saturation point, 66\% of the $K$ steps, has a two-level bootstrap interval of [55\%, 80\%].
The earlier a model saturates, the more steps \method{} removes (Spearman $-0.69$, permutation $p = 0.001$; bootstrap interval [$-0.88$, $-0.38$]).

\endgroup

\section{Licenses of Artifacts}
\label{app:licenses}

Table~\ref{tab:licenses} lists the licenses of the data and models we use.
We use all of them for research, which is consistent with their licenses and intended use.
ASDiv is licensed for non-commercial use, and we use it only for evaluation.
MultiArith, AddSub and SingleEq do not state a license on the pages we obtained them from.
We use them only for evaluation, as in prior work on arithmetic reasoning.
Our code and gates will be released under the Apache-2.0 license.

\begin{table}[!htb]
  \centering
  \small
  \setlength{\tabcolsep}{3pt}
  \resizebox{\columnwidth}{!}{%
  \begin{tabular}{lll}
    \toprule
    Artifact & Source & License \\
    \midrule
    \multicolumn{3}{l}{\emph{Data}} \\
    GSM8K-Aug & \nolinkurl{zen-E/GSM8k-Aug} & Apache-2.0 \\
    GSM8K & \nolinkurl{openai/gsm8k} & MIT \\
    GSM-Hard & \nolinkurl{reasoning-machines/gsm-hard} & MIT \\
    SVAMP & \nolinkurl{arkilpatel/SVAMP} & MIT \\
    MultiArith & \nolinkurl{ChilleD/MultiArith} & not stated \\
    ASDiv & \nolinkurl{chaochun/nlu-asdiv-dataset} & CC BY-NC 4.0 \\
    AddSub, SingleEq & \nolinkurl{kojima-takeshi188/zero_shot_cot} & not stated \\
    \midrule
    \multicolumn{3}{l}{\emph{Backbones}} \\
    Qwen3.5-0.8B & \nolinkurl{Qwen/Qwen3.5-0.8B} & Apache-2.0 \\
    Gemma-4-E2B & \nolinkurl{google/gemma-4-E2B-it} & Apache-2.0 \\
    Ministral-3-3B & \nolinkurl{mistralai/Ministral-3-3B-Instruct-2512-BF16} & Apache-2.0 \\
    GPT-2 & \nolinkurl{openai-community/gpt2} & MIT \\
    Llama-3.2-1B & \nolinkurl{meta-llama/Llama-3.2-1B-Instruct} & Llama 3.2 Community \\
    \midrule
    \multicolumn{3}{l}{\emph{Public latent-CoT checkpoints}} \\
    CODI GPT-2 & \nolinkurl{zen-E/CODI-gpt2} & MIT \\
    CODI Llama-3.2-1B & \nolinkurl{zen-E/CODI-llama3.2-1b-Instruct} & MIT \\
    SIM-CoT (CODI) GPT-2 & \nolinkurl{internlm/SIM_COT-GPT2-CODI} & MIT \\
    SIM-CoT (CODI) Llama-3.2-1B & \nolinkurl{internlm/SIM_COT-LLaMA3-CODI-1B} & MIT \\
    LWTS-SFT, LWTS-RL & \nolinkurl{Lapisbird/Llama-adaLR-model-latent-6*} & Llama 3.2 Community \\
    \bottomrule
  \end{tabular}}
  \caption{Licenses of the artifacts we use, as stated on their Hugging Face or GitHub pages.}
  \label{tab:licenses}
\end{table}

\end{document}